\PassOptionsToPackage{table}{xcolor}
\documentclass[letterpaper]{article}
\usepackage{aaai2027}

\usepackage[hyphens]{url}
\usepackage{graphicx}
\usepackage{natbib}
\usepackage{caption}
\usepackage[table]{xcolor}
\usepackage{booktabs}
\usepackage{multirow}
\usepackage{tabularx}
\usepackage{array}

\definecolor{rowgray}{gray}{0.92}

\newcolumntype{Y}{>{\centering\arraybackslash}X}

\providecommand{\ours}{\textsc{AVATAR}}
\usepackage{amsmath}
\usepackage{amssymb}
\usepackage{amsfonts}
\usepackage{adjustbox}
\title{AVATAR: Accelerating Flow-Based Action Policies via Adaptive Velocity Allocation across Trajectory and Refinement}
\author{
    Xikang Guan\textsuperscript{\rm 1},
    Yanqi Bao\textsuperscript{\rm 2}\setcounter{footnote}{1}\thanks{Project leader: Yanqi Bao.},
    Peiyang Wang\textsuperscript{\rm 1},
    Zhengqing Chen\textsuperscript{\rm 2},
    Jing Huo\textsuperscript{\rm 1}\setcounter{footnote}{0}\thanks{Corresponding author: Jing Huo.}
}
\affiliations{
    \textsuperscript{\rm 1}School of Computer Science, Nanjing University\\
    \textsuperscript{\rm 2}Horizon Robotics\\
    \url{xikangguan@smail.nju.edu.cn}, \url{py_wang@smail.nju.edu.cn}, \url{huojing@nju.edu.cn}\\
    \url{yanqibao1997@gmail.com}, \url{zhengqing.chen@horizon.cc}
}

\begin{document}

\maketitle

\begin{abstract}
Dense iterative inference in flow-based action policies introduces substantial latency at each replanning cycle, posing a major challenge for responsive robotic manipulation.
Prior acceleration methods mainly focus on denoising redundancy along integration time and remain limited in three aspects: dependence on task- or model-specific training data, limited explicit adaptation, and largely overlooked action-time redundancy.
To address these limitations, we explicitly analyze structured redundancy along integration time and action time, and propose AVATAR, a training-free adaptive caching framework that jointly exploits such two time dimensions to accelerate flow-based action inference.
Along integration time, AVATAR performs action-aware adaptive allocation of denoising computation based on online action dynamics.
Along action time, AVATAR uses fine-grained caching and latent alignment to enable token-level vector-field reuse across neighboring and temporally overlapping action tokens.
Experiments on two robotic manipulation benchmarks and three
representative flow-based VLA/WAM policies show that AVATAR
achieves $4.93$--$5.67\times$ action-generation speedup while
maintaining competitive task success, outperforming prior
acceleration methods in both efficiency and success.
Further evaluations demonstrate $2.05$--$2.18\times$
end-to-end inference speedup and validate the effectiveness
of AVATAR in real-world robotic manipulation.
Our project page is available at
\url{https://xxkkxxx.github.io/AVATAR-Project/}.
\end{abstract}

\section{Introduction}
\label{sec:intro}

Flow-based action policies have emerged as a powerful paradigm for Vision-Language-Action (VLA) systems and World-Action Models (WAMs), enabling strong manipulation performance by generating action through iterative vector-field integration from noise~\cite{lipman2023flowmatch,black2025pi0,wam2026,yuan2026fastwam}.
However, existing methods typically use a dense and fixed inference schedule at every replanning cycle, applying the same computation to all action tokens and integration steps regardless of task-phase complexity~\cite{chun2025dasip}.
Such one-size-fits-all inference is often wasteful for simple or quasi-static subtasks, increasing action-generation latency and limiting the control frequency and responsiveness of physical robots.

Recent work has primarily exploited redundancy along the integration-time dimension, i.e., the denoising trajectory, by reducing or skipping denoising steps~\cite{yang2025efficientvla,ji2026bac,chun2025dasip,ji2026sparseactiongen,ji2026testtimesparsity}.
Their step-selection rules often rely on auxiliary predictors or learned policies that require additional training, making the acceleration potentially dependent on training-data coverage and limiting explicit, criterion-driven adaptation.
Moreover, these methods largely overlook temporal redundancy among action tokens: neighboring tokens within a predicted chunk and temporally aligned tokens across consecutive receding-horizon chunks tend to share similar vector-field predictions.

\begin{figure}[!t]
    \centering
    \includegraphics[width=\columnwidth]{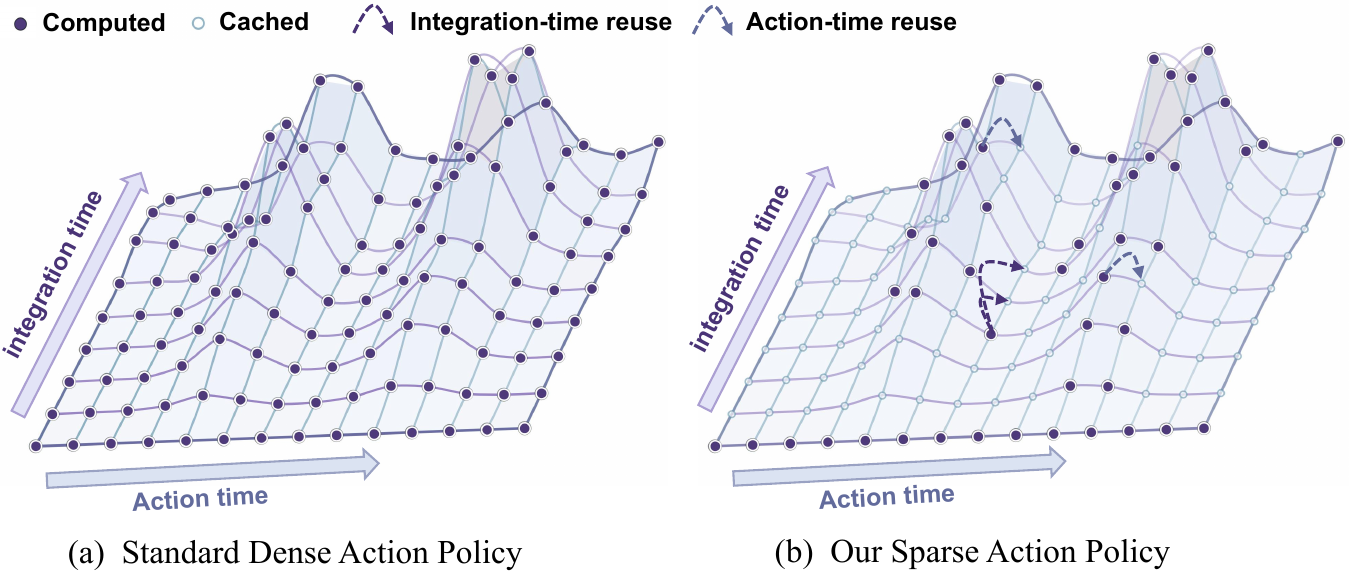}
    \caption{\textbf{AVATAR sparsifies the action-generation lattice.}
    Standard flow-based action inference densely evaluates the full
integration-time--action-time lattice, despite highly non-uniform redundancy.
AVATAR instead concentrates fresh evaluations in irregular regions and reuses
cached vector fields along integration time and action time.
    }
    \label{fig:vs_action}
\end{figure}

\begin{figure*}[!t]
    \centering
    \includegraphics[width=\textwidth]{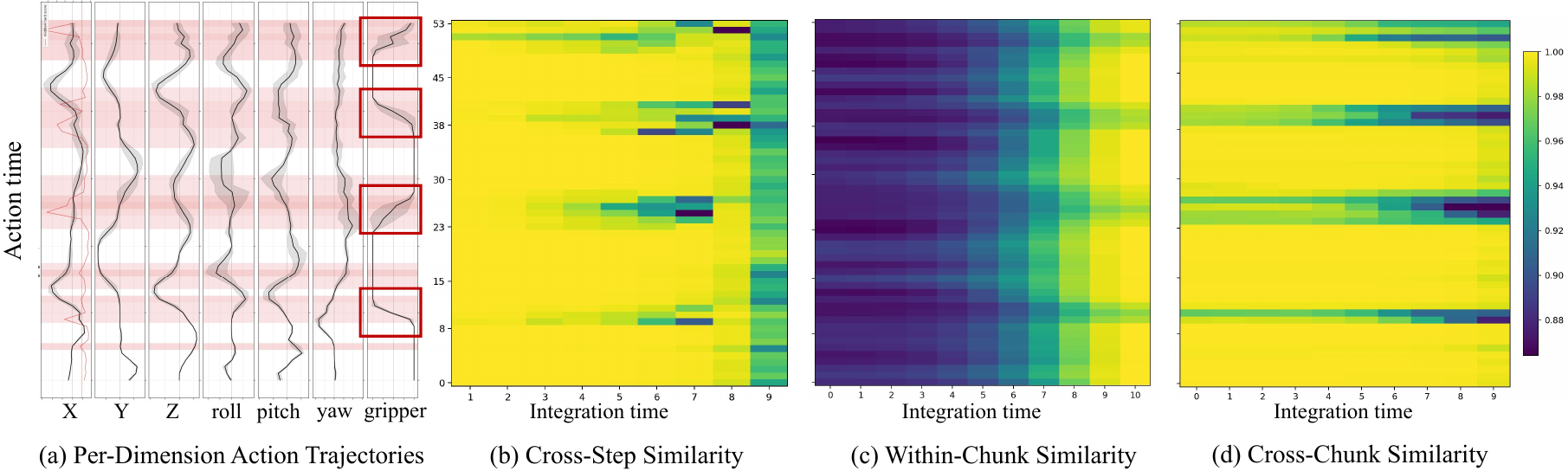}
    \caption{\textbf{Structured and non-uniform regularity across integration time and
action time.}
(a) Per-dimension action trajectories.
(b) Adjacent-step vector fields are highly similar for most chunks, while their chunk-wise variation closely follows the gripper variation in (a) and similarity decreases during later integration steps.
(c) In contrast to the declining similarity between adjacent integration steps, neighboring action positions become more similar in later steps, providing a complementary source of acceleration to integration-time reuse.
(d) Temporally aligned overlap between consecutive chunks remains highly similar, with first-step similarity persisting through subsequent integration steps over most overlapping positions, supporting cross-chunk reuse.
}
    \label{fig:anas}
\end{figure*}

To overcome these limitations, we propose AVATAR, a training-free adaptive caching framework for accelerating flow-based action inference by jointly exploiting computational redundancy along integration time and action time.
AVATAR combines an action-aware adaptive strategy for integration-time denoising allocation with fine-grained action-time caching, enabling effective sparsification across both dimensions, as shown in Fig.~\ref{fig:vs_action}.
This joint design is motivated by two complementary forms of redundancy in flow-based action inference.

Along integration time, adjacent denoising steps often yield similar vector-field predictions, but this redundancy is highly non-uniform.
Trajectories typically exhibit a boomerang-like structure, with an early near-linear segment followed by a late refinement stage where most curvature accumulates.
More importantly, as shown in Fig.~\ref{fig:anas}(a) and (b), the first-step variation in the gripper component strongly correlates with the remaining refinement demand, providing an action-aware online signal for cycle-specific computation allocation.
Based on these observations, AVATAR prioritizes fresh vector-field evaluations at informative integration steps and uses this first-step gripper change as an online probe to determine the subsequent denoising budget.

Along action time, redundancy arises from the similarity of temporally neighboring or aligned action tokens.
As shown in Fig.~\ref{fig:anas} (c) and (d), neighboring tokens within a chunk and temporally aligned tokens across consecutive receding-horizon chunks often share similar vector-field predictions during regular motion, motivating fine-grained token-level reuse.
AVATAR exploits this redundancy through both intra-chunk and inter-chunk caching.
Within the current chunk, AVATAR groups neighboring action positions according to the similarity of their latent action tokens at the preceding integration step, evaluates one anchor per group, and reuses the anchor output for the remaining positions. This token-level grouping effectively allocates fresh velocity computation to representative action positions.
Across consecutive sliding chunks, AVATAR shifts cached predictions from the previous chunk's unexecuted suffix by the execution horizon and reuses them at temporally overlapping positions with high first-step vector-field similarity.
Since temporal alignment alone does not guarantee latent-state alignment, AVATAR assigns shared initial noise to overlapping positions, aligning their latent starting points and improving the reliability of cross-chunk reuse.

We evaluate AVATAR on two robotic manipulation benchmarks with three representative flow-based VLA and WAM policies ($\pi_{0.5}$, FastWAM and ImageWAM). Across models and tasks, AVATAR reduces action-generation latency by 4.93--5.67$\times$ while maintaining competitive task success. Compared with prior acceleration methods, it achieves lower latency with higher task success.

Our main contributions are summarized as follows:
\begin{itemize}
    \item We analyze flow-based action inference and reveal structured, non-uniform redundancy across integration time and action time, including an action-aware first-step signal and strong token-level temporal similarity.

    \item We propose AVATAR, a plug-and-play and training-free adaptive caching framework that combines action-aware denoising allocation with intra-chunk and inter-chunk token-level cache reuse.

    \item We show that AVATAR reduces action-generation latency by 4.9--5.6$\times$ across two manipulation benchmarks and three flow-based VLA/WAM policies, while preserving competitive task success and outperforming prior acceleration methods.
\end{itemize}

\section{Related Work}
\label{sec:related_work}

\begin{figure*}[!t]
    \centering
    \includegraphics[width=\textwidth]{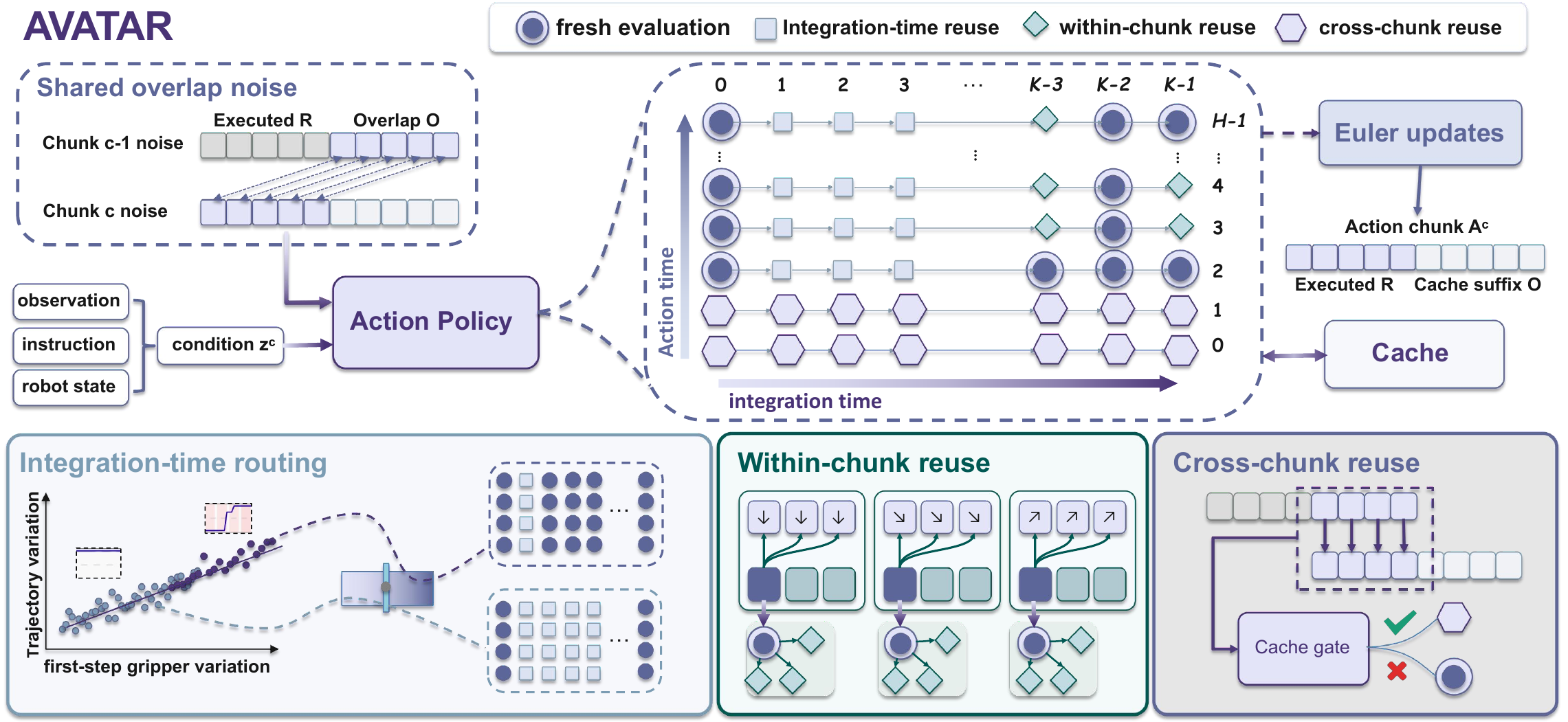}
\caption{\textbf{Overview of AVATAR.}
At each replanning cycle, AVATAR initializes temporally overlapping action
positions with shared noise and sparsifies the integration-step--action-position
lattice through fresh evaluation, integration-time reuse, within-chunk reuse,
and cross-chunk reuse. A first-step gripper-based signal adaptively routes fresh evaluations along integration time, while local similarity and temporal overlap enable reuse within and across action chunks. Euler updates integrate the resulting vector fields
to produce the action chunk and cache information for the next cycle.}
    \label{fig:frame}
\end{figure*}

\noindent
\subsection{Flow-based robotic action policies.}
Generative robot policies generate action sequences by repeatedly integrating a learned
vector field from noise toward actions~\citep{chi2023diffusion,lipman2023flowmatch, liu2026sego}.
Flow matching underlies generalist VLAs~\citep{black2025pi0,black2025pi05,bjorck2025gr00t,
zheng2026xvla,zhang2025digflow,shukor2025smolvla} and WAMs that combine visual world modeling with a flow-based Action Expert~\citep{wam2026,yuan2026fastwam,li2026lingbotva,
ye2026gigaworldpolicy,yu2026maskwam,bi2025motusunifiedlatentaction}.
These policies typically predict action chunks, reducing the effective control horizon while assigning an explicit temporal position to every action token~\citep{action_chunking}.
At each replanning cycle, these policies repeatedly evaluate the action head
over action tokens and integration steps, making iterative generation a direct
latency bottleneck.

\noindent
\subsection{Efficient diffusion and flow inference.}
Caching methods exploit similarity between adjacent sampling steps.
DeepCache reuses U-Net features, while FORA and $\Delta$-DiT introduce
training-free schedules for diffusion transformers~\citep{ma2024deepcache,
selvaraju2024fora,chen2024delta}.
Learning-to-Cache learns layer-wise schedules, TeaCache and AdaCache adapt
reuse in video diffusion, and ToCa caches features at token
granularity~\citep{ma2024learningtocache,liu2025teacache,
kahatapitiya2024adacache,
zou2025toca}.
These methods establish non-uniform feature redundancy across sampling steps,
layers, and image or video tokens. However, their schedules do
not transfer directly to action policies because the data
characteristics and model architectures differ~\citep{ji2026bac}.

\noindent
\subsection{Accelerating iterative action generation.}
Action-policy acceleration has followed distillation, warm starts, feature caching.
OneDP, Consistency Policy, and VDD distill diffusion policies into one-step, consistency, or mixture-of-experts generators, while SnapFlow progressively distills a flow-based VLA~\citep{wang2025onedp,prasad2024consistency,zhou2024vdd,luan2026snapflow}.
AdaFlow instead adjusts its ODE step size from a conditional-variance estimate~\citep{adaflow}.
Streaming Diffusion Policy, RNR-DP, and Falcon warm-start generation from partially denoised trajectories produced during earlier replanning cycles~\citep{hoeg2025streaming,chen2025rnrdp,chen2025falcon}.
EfficientVLA applies a fixed feature-reuse schedule in the action head, whereas BAC derives block-specific schedules from activation similarity~\citep{yang2025efficientvla,ji2026bac}.
Sparse ActionGen and Test-time Sparsity learn residual-block pruning and cache
reuse, with the latter also exploiting earlier rollout
iterations~\citep{ji2026sparseactiongen,ji2026testtimesparsity}.
AVATAR instead allocates fresh per-position vector-field evaluations across
integration steps and action positions without training an auxiliary router or
pruner.

\section{Preliminaries}
\label{sec:preliminaries}

\subsection{Flow-Based Action Generation}

At replanning cycle $c$, the policy encodes the current visual observations, language instruction, and robot state into conditioning features $z^c$.
Suppressing the batch axis, let $X_k^c,V_k^c\in\mathbb{R}^{H\times D}$, where $H$ and $D$ denote the action horizon and action dimension, respectively; the token and coordinate indices $h\in\{0,\ldots,H-1\}$ and $d\in\{0,\ldots,D-1\}$ are zero-based.
The sampler draws $X_0^c$ with independent standard-normal entries and uses a $K$-step normalized schedule $1=\tau_0>\cdots>\tau_K=0$, where $K\geq2$.
For $k\in\{0,\ldots,K-1\}$, the action expert predicts
\begin{equation}
    V_k^c = v_\theta\!\left(X_k^c,\tau_k;z^c\right),
    \label{eq:velocity}
\end{equation}
and Euler integration updates the state by
\begin{equation}
    X_{k+1}^c = X_k^c + \Delta\tau_k V_k^c,
    \qquad \Delta\tau_k=\tau_{k+1}-\tau_k.
    \label{eq:euler}
\end{equation}
Here, $\tau=1$ denotes noise and $\tau=0$ denotes actions; thus $\Delta\tau_k<0$, and $A^c=X_K^c$ is the normalized action chunk.
Benchmark adapters apply denormalization and execution-space transforms afterward.
We call the ordered sequence $\mathcal{V}^c=(V_0^c,\ldots,V_{K-1}^c)$ the \emph{velocity trajectory} of chunk $c$.

\subsection{Receding-Horizon Execution}

The policy predicts $H$ actions, executes only a prefix of length $R\in\{1,\ldots,H\}$, and replans from a new observation, yielding nominal overlap $O=H-R$.
For each $h\in\{0,\ldots,O-1\}$, token $h$ of chunk $c$ is temporally aligned with token $R+h$ of chunk $c-1$; new conditioning can change their predicted values, so alignment does not validate cached quantities.

\section{Method}
\label{sec:method}

\subsection{AVATAR Overview}
\label{sec:overview}

Standard flow inference evaluates a $K\times H$ lattice indexed by integration
step $k$ and action position $h$. AVATAR sparsifies this lattice without
changing the pretrained vector field $v_\theta$. The dense first step advances
the latent state, provides a cycle-specific step-allocation signal, and
establishes similarities for later reuse. The signal selects a cycle-specific
set of fresh integration steps $\mathcal U_c$. At a selected step, AVATAR first
tests temporally aligned predictions from the preceding chunk, then evaluates
one anchor per locally regular neighborhood among the remaining positions.
Unselected steps reuse the most recently applied vector field. The mixture of
fresh and reused predictions is denoted by
$\widehat V_k^c\in\mathbb R^{H\times D}$ and updates the latent state through
Eq.~\eqref{eq:euler}. Full inference is recovered when every step and action
position is evaluated freshly.

\subsection{Caching along Integration Time}
\label{sec:integration_allocation}

\paragraph{Trajectory regularity.}
We identify where integration-time computation is informative. For a dense
trajectory, let $\operatorname{vec}_{\mathcal D}(V_k^c)$ flatten
the coordinates in $\mathcal D\subseteq\{0,\ldots,D-1\}$ over all action
positions. For $0\leq k<K-1$, we measure directional change between adjacent
vector fields by
\begin{equation}
    d_{c,k}^{\mathcal D}
    =1-\operatorname{cos}\!\left(
        \operatorname{vec}_{\mathcal D}(V_k^c),
        \operatorname{vec}_{\mathcal D}(V_{k+1}^c)
    \right).
    \label{eq:adjacent_velocity_dissim}
\end{equation}
This profile characterizes
directional variation along the vector-field trajectory, rather than task or
denoising difficulty. It follows the boomerang-like structure: an early near-linear phase precedes a late refinement phase where most directional change accumulates. We denote the mean valid
$d_{c,k}^{\mathcal D}$ by $r_c^{\mathcal D}$. Its variation across replanning
cycles motivates adaptive allocation, but the complete-trajectory statistic is
used only for analysis.

\paragraph{First-step gripper-velocity probe.}
The refinement demand of a chunk can be characterized offline by the
average directional change between adjacent vector-field predictions over
the remaining integration trajectory. However, computing this quantity
requires completing the full trajectory and is therefore unavailable for
online computation allocation. AVATAR instead derives a low-cost proxy from
the dense vector-field evaluation already required at $k=0$.

\begingroup{}
Let $\mathcal{G}$ denote the set of gripper coordinates
in the action representation, and define
\begin{equation}
    u_{c,h,g} = V^c_{0,h,g}, \qquad g\in\mathcal{G},
\end{equation}
as the first-step velocity profile of gripper coordinate
$g$ over action positions $h\in\{0,\ldots,H-1\}$.
AVATAR measures the temporal variation across the action
horizon using
\begin{equation}
    f_{\mathrm{std}}^c =
    \max_{g\in\mathcal{G}}\operatorname{Std}_h(u_{c,h,g}).
    \label{eq:gripper_std}
\end{equation}
For single-gripper policies, $\mathcal{G}=\{g\}$.
For bimanual policies, $\mathcal{G}=\{g_L,g_R\}$,
and the maximum captures pronounced variation in either
gripper. A small $f_{\mathrm{std}}^c$ indicates limited
gripper-velocity variation across the chunk, whereas a
large value often corresponds to interaction-sensitive
phases such as grasping, releasing, or contact transitions.
This statistic serves as an empirical proxy for refinement
demand rather than a restriction on the action
representation. We further examine its extension to
dexterous hand-joint representations in Appendix~\ref{app:results}.
\endgroup{}

Using model-specific statistics obtained from an unlabeled calibration
split, AVATAR computes the standardized routing score
\begin{equation}
    s_c
    =
    \frac{
        f_{\mathrm{std}}^{c} - \mu_{\mathrm{std}}
    }{
        \max\left(
            \sigma_{\mathrm{std}},
            \epsilon_{\mathrm{std}}
        \right)
    }.
    \label{eq:gripper_probe_score}
\end{equation}
As shown in Fig.~\ref{fig:anas1} (b) and (c), $f_{\mathrm{std}}^{c}$ is strongly
associated with the subsequent variation of vector-field predictions and
accurately identifies chunks with high refinement demand. This empirical
evidence motivates its use as a training-free online cue for selecting the
integration schedule, without using task rewards,
environment feedback, or an auxiliary difficulty predictor.

\paragraph{Trajectory-aware step allocation.}
The boomerang profile determines where fresh evaluations are useful, while
$s_c$ determines how many the current cycle receives. Let
$\mathcal B\subseteq\{2,\ldots,K\}$ be an ordered set of admissible budgets and
let the monotone quantizer $Q:\mathbb R\rightarrow\mathcal B$, including its
thresholds, be fixed on the calibration split. AVATAR sets $B_c=Q(s_c)$ and
selects
\begin{equation}
    \mathcal U_c
    =\{0\}\cup\{K-B_c+1,\ldots,K-1\}.
    \label{eq:adaptive_step_set}
\end{equation}
The mandatory first evaluation is therefore followed by a reusable near-linear
segment, while fresh evaluations concentrate in the late refinement stage.
At an unselected step $k$, every position reuses its most recent applied
prediction from
$u_c(k)=\max\{j\in\mathcal U_c:j<k\}$, and all latent states still advance
through Eq.~\eqref{eq:euler}. The choice $B_c=K$ recovers the dense
integration-step schedule; full dense inference additionally disables both
forms of action-time reuse.

\subsection{Caching along Action Time}
\label{sec:action_time_cache}

AVATAR exploits action-time redundancy both within an action chunk and
across consecutive replanning chunks. Both mechanisms use a conservative
compatibility test to determine whether a cached source prediction can
replace the prediction at a target action position.

For a target prediction $p\in\mathbb{R}^{D}$ and a candidate source
prediction $q\in\mathbb{R}^{D}$, pairs with either norm below
$\epsilon_{\mathrm{norm}}>0$ are rejected; otherwise,
{\small
\begin{equation}
    \operatorname{Compat}(p\!\leftarrow\!q;\alpha,\beta)
    =
    \mathbb{I}\!\left[
        \cos(p,q)\geq\alpha
        \ \land\
        \frac{\|p-q\|_2}{\|p\|_2}\leq\beta
    \right].
    \label{eq:compatibility}
\end{equation}
}

Here, $\mathbb{I}[\cdot]$ is the indicator function. The cosine term
measures directional agreement, while the relative $\ell_2$ term limits
scale-sensitive deviation from the target prediction. The thresholds
$\alpha$ and $\beta$ control the two criteria, respectively. Separate
threshold pairs are calibrated for within- and cross-chunk reuse.

\subsubsection{Within-Chunk Reuse}
\label{sec:within_chunk}

At each selected integration step $k\geq1$, AVATAR constructs local reuse
groups using the latent action tokens from the preceding denoising step,
$X_{k-1}^c$. The positions are scanned along action time, with the first
available position selected as an anchor. A later position $h$ is assigned
to the most recent anchor $a$ when
$\operatorname{Compat}(X_{k-1,h}^{c}\!\leftarrow\!
X_{k-1,a}^{c};\alpha_{\mathrm{in}},\beta_{\mathrm{in}})=1$
and $h-a\leq S$, where $S$ denotes the maximum neighborhood span. Otherwise,
position $h$ becomes a new anchor.

All anchors in $\mathcal A_{c,k}$ are evaluated together in one partial
Action Expert forward while retaining their original positional indices.
Each compatible non-anchor position then reuses the current-step Action
Expert output of its assigned anchor, i.e.,
$\widehat V_{k,h}^{c}=\widetilde V_{k,a_{c,k}(h)}^{c}$, where
$\widetilde V_{k,a}^{c}$ denotes the partial-forward vector-field output for anchor
$a$ and $a_{c,k}(h)$ records the anchor assigned to position $h$.
Operationally, this token-level reuse implements velocity allocation:
fresh Action Expert computation is assigned only to the anchors, while
each non-anchor uses the vector field determined by its assigned anchor
output in the Euler update. The grouping is recomputed at every selected
step so that the reuse neighborhoods can adapt to the evolving action-token
trajectory. The partial forward is therefore treated as a sparse current-step
evaluation rather than as a slice of the corresponding dense forward.

The active-token attention and full-horizon reconstruction are detailed in
Appendix~\ref{app:eval-protocol}.

\subsubsection{Overlap-Consistent Noise Initialization}
\label{sec:shared_noise}

Cross-chunk reuse requires both temporal correspondence and latent-state
alignment because $v_\theta$ depends on the current conditioning context
and latent state. Independently sampled initial noise would place temporally
aligned positions on different flow trajectories before reuse begins.

Suppose the immediately preceding chunk belongs to the same episode and
uses the same action horizon and integration schedule. If chunk $c-1$
executes a prefix of length $R$, the two chunks have an overlap of
$O=H-R$. AVATAR initializes the current chunk as
\begin{equation}
    X_{0,h}^{c}
    =
    \begin{cases}
        X_{0,R+h}^{c-1},
        & 0\leq h<O,\\
        \xi_h,\quad \xi_h\sim\mathcal N(0,I_D),
        & O\leq h<H,
    \end{cases}
    \label{eq:shared_noise}
\end{equation}
where $I_D$ is the $D$-dimensional identity matrix. Thus, temporally
overlapping positions share the same initial noise, whereas newly introduced
suffix positions receive independent noise. When no compatible preceding
chunk is available, all positions are initialized independently.

Shared-noise initialization aligns only the latent starting points. The
dense first-step compatibility test remains necessary because the
conditioning context changes between replanning cycles.

\subsubsection{Cross-Chunk Reuse}
\label{sec:cross_chunk}

Suppose chunk $c-1$ predicts $H$ actions and executes its first $R$
actions. Its position $R+h$ is temporally aligned with position $h$ of
chunk $c$ for $0\leq h<O=H-R$. AVATAR caches the applied vector-field
trace
$\widehat{\mathcal V}^{c-1}=(\widehat V_{0}^{c-1},\ldots,
\widehat V_{K-1}^{c-1})$, where each entry records the vector field
actually used to update the latent state, whether it was freshly evaluated
or reused.

After overlap-consistent noise initialization, AVATAR performs the mandatory
dense evaluation at $k=0$. It then uses the current and cached first-step
predictions to validate each temporally aligned position. Specifically, the
accepted set $\mathcal C_c$ contains positions satisfying
$\operatorname{Compat}(V_{0,h}^{c}\!\leftarrow\!
\widehat V_{0,R+h}^{c-1};
\alpha_{\mathrm{cross}},\beta_{\mathrm{cross}})=1$.

At each subsequent selected integration step $k\geq1$, an accepted position
$h\in\mathcal C_c$ reuses the matched prediction
$\widehat V_{k,R+h}^{c-1}$ from the preceding chunk. Rejected overlapping
positions, newly introduced suffix positions, and cycles without a compatible
preceding trace are handled by within-chunk grouping. A rejected position
retains its overlap-consistent initial noise but does not reuse the preceding
chunk's vector-field predictions.

The first-step comparison serves as an empirical compatibility gate under the current conditioning context. Together, shared-noise initialization and first-step similarity strongly predict agreement along the subsequent integration trajectory: as shown in Fig.~\ref{fig:anas}(d), temporally aligned overlaps remain highly similar across most later steps, supporting reliable cross-chunk reuse.

\section{Experiments}
\label{sec:experiments}

\begin{table*}[t]
    \centering
    \small
    \renewcommand{\arraystretch}{1.04}
    \setlength{\tabcolsep}{3pt}
\newcolumntype{N}[1]{>{\hsize=#1\hsize\linewidth=\hsize\raggedleft\arraybackslash\leavevmode}X}
    \begin{tabularx}{\textwidth}{ll*{2}{N{0.85}N{0.90}N{1.00}N{1.25}}}
        \toprule
        & & \multicolumn{4}{c}{RoboTwin 2.0}
        & \multicolumn{4}{c}{LIBERO} \\
        \cmidrule(lr){3-6}\cmidrule(lr){7-10}
        Policy & Method
        & Avg. (\%) & Lat. (ms) & Speedup & E2E Speedup
        & Avg. (\%) & Lat. (ms) & Speedup & E2E Speedup \\
        \midrule
        \multirow{4}{*}{$\pi_{0.5}$}
        & Dense
        & 79.7 & 196.6 & 1.00$\times$ & 1.00$\times$
        & 97.1 & 188.9 & 1.00$\times$ & 1.00$\times$ \\
        & EfficientVLA
        & 71.2 & 99.8 & 1.97$\times$ & 1.43$\times$
        & 96.4 & 86.4 & 2.19$\times$ & 1.46$\times$ \\
        & BAC
        & 74.6 & 76.9 & 2.56$\times$ & 1.51$\times$
        & 95.9 & 72.1 & 2.62$\times$ & 1.57$\times$ \\
        \rowcolor{rowgray}\cellcolor{white}
        & \textbf{\ours}
        & 78.9 & 37.5 & 5.24$\times$ & 2.06$\times$
        & 96.2 & 33.3 & 5.67$\times$ & 2.17$\times$ \\
        \midrule
        \multirow{4}{*}{FastWAM}
        & Dense
        & 91.4 & 364.7 & 1.00$\times$ & 1.00$\times$
        & 97.2 & 325.0 & 1.00$\times$ & 1.00$\times$ \\
        & EfficientVLA
        & 87.8 & 128.4 & 2.84$\times$ & 1.66$\times$
        & 96.3 & 120.2 & 2.70$\times$ & 1.56$\times$ \\
        & BAC
        & 89.4 & 117.9 & 3.09$\times$ & 1.81$\times$
        & 97.0 & 113.7 & 2.86$\times$ & 1.64$\times$ \\
        \rowcolor{rowgray}\cellcolor{white}
        & \textbf{\ours}
        & 90.2 & 65.8 & 5.54$\times$ & 2.18$\times$
        & 97.5 & 57.7 & 5.63$\times$ & 2.09$\times$ \\
        \midrule
        \multirow{4}{*}{ImageWAM}
        & Dense
        & 92.1 & 143.4 & 1.00$\times$ & 1.00$\times$
        & 97.6 & 162.8 & 1.00$\times$ & 1.00$\times$ \\
        & EfficientVLA
        & 87.5 & 89.2 & 1.61$\times$ & 1.34$\times$
        & 97.0 & 88.0 & 1.85$\times$ & 1.41$\times$ \\
        & BAC
        & 88.8 & 62.5 & 2.29$\times$ & 1.55$\times$
        & 96.9 & 66.4 & 2.45$\times$ & 1.59$\times$ \\
        \rowcolor{rowgray}\cellcolor{white}
        & \textbf{\ours}
        & 91.2 & 29.0 & 4.94$\times$ & 2.07$\times$
        & 97.2 & 33.0 & 4.93$\times$ & 2.05$\times$ \\
        \bottomrule
    \end{tabularx}
    \caption{
        \textbf{Main comparison on RoboTwin 2.0 and LIBERO.}
        Results cover three policies across both benchmarks. RoboTwin 2.0
        reports the mean over clean and randomized settings, while LIBERO
        reports the unweighted mean over the four official suites. \ours{}
         jointly uses adaptive integration, within-chunk reuse, and cross-chunk
        reuse. Latency and speedup are reported relative to the matched dense
        policy, with EfficientVLA~\citep{yang2025efficientvla} and
        BAC~\citep{ji2026bac} included as matched acceleration baselines.
    }
    \label{tab:main-results}
\end{table*}

\begin{figure*}[!t]
    \centering
    \includegraphics[width=\textwidth]{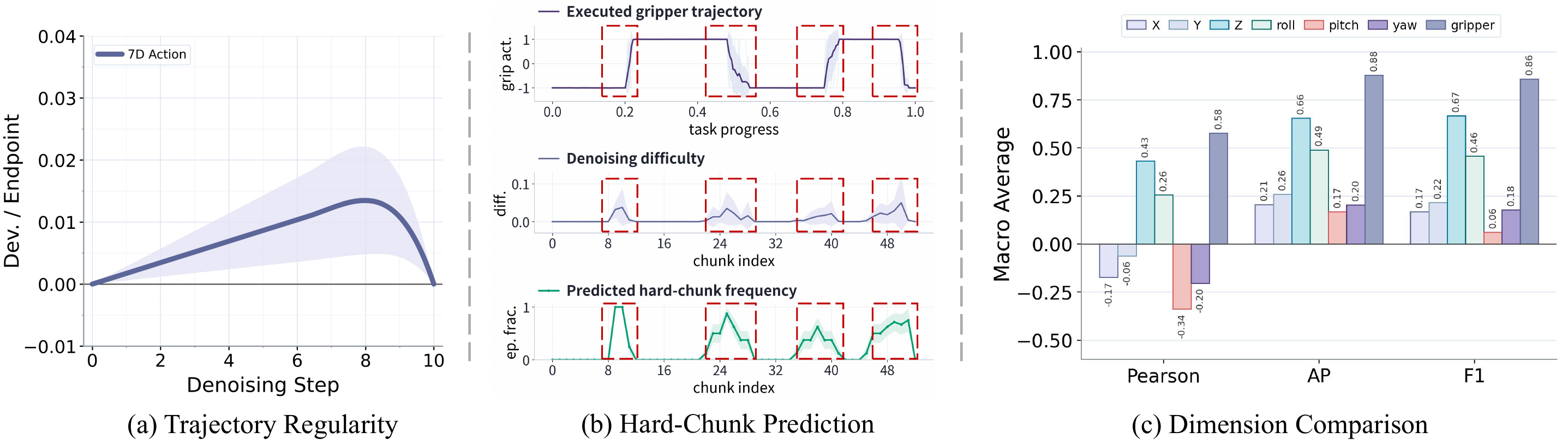}

    \caption{    \textbf{Integration-time regularity and first-step refinement probing.}
    (a) Integration trajectories exhibit an early near-linear phase followed
    by nonlinear late refinement, motivating reuse at early steps and fresh
    evaluations near the end of the trajectory.
    (b) The standard deviation of the first-step gripper-velocity profile
    effectively predicts high-refinement chunks, where offline refinement
    demand is defined as the mean dissimilarity between adjacent vector-field
    predictions over the remaining integration trajectory.
    (c) Compared with signals constructed from other action dimensions, the
    gripper-based probe achieves the strongest Pearson correlation, average
    precision, and F1 score.
}
    \label{fig:anas1}
\end{figure*}

\begin{figure}[t]
    \centering
    \def\RealRobotFrameTimes{$t=0.00$, $7.84$, and $15.64$\,s}
\begingroup
\setlength{\tabcolsep}{0pt}
\renewcommand{\arraystretch}{1.0}
\begin{tabular}{@{}>{\centering\arraybackslash}m{0.42\columnwidth}@{\hspace{3pt}}>{\centering\arraybackslash}m{0.42\columnwidth}@{}}
{\small\bfseries AVATAR} & {\small\bfseries Dense} \\
\includegraphics[width=\linewidth]{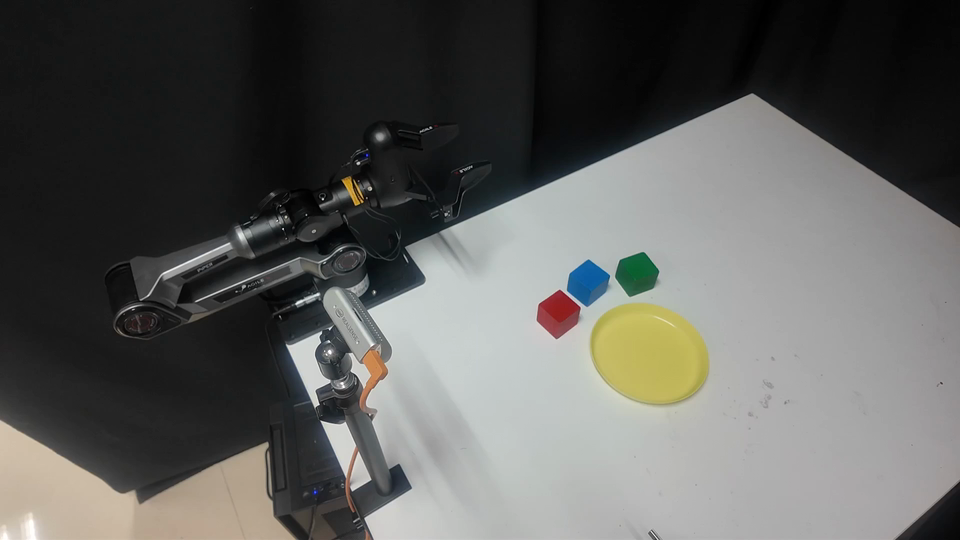} & \includegraphics[width=\linewidth]{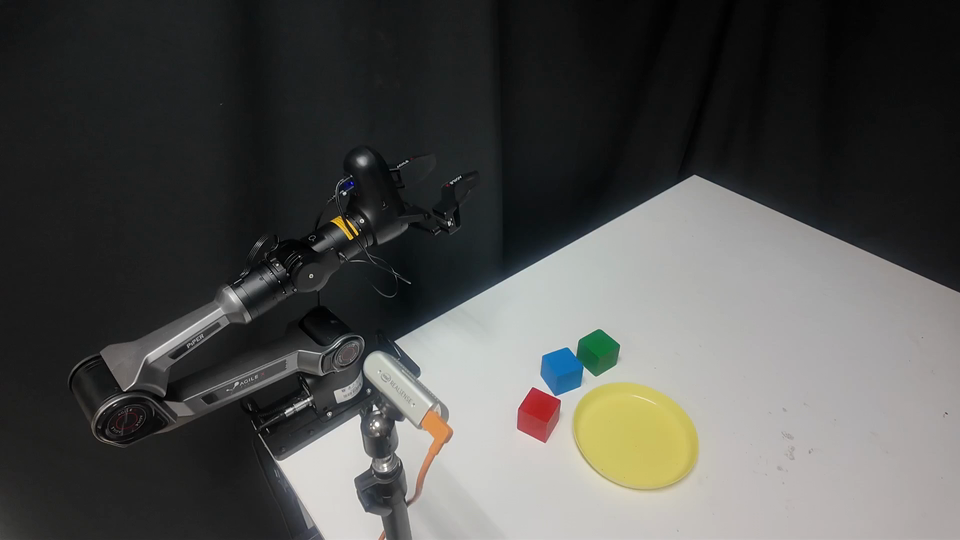} \\
\noalign{\vskip 3pt}
\includegraphics[width=\linewidth]{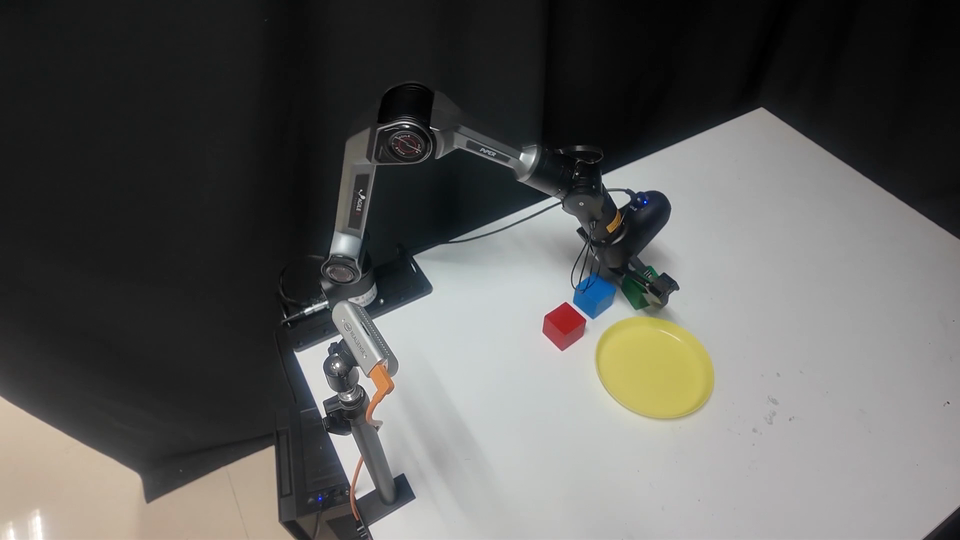} & \includegraphics[width=\linewidth]{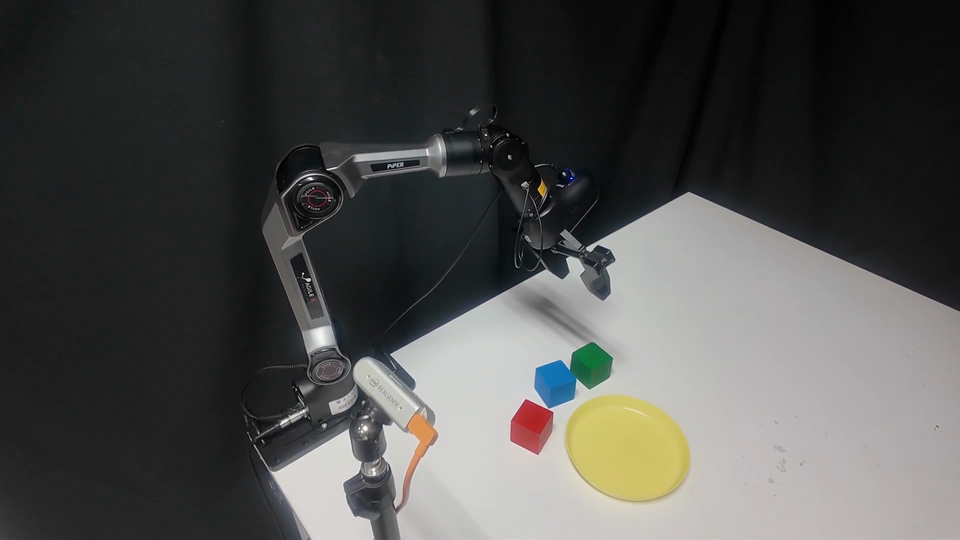} \\
\noalign{\vskip 3pt}
\includegraphics[width=\linewidth]{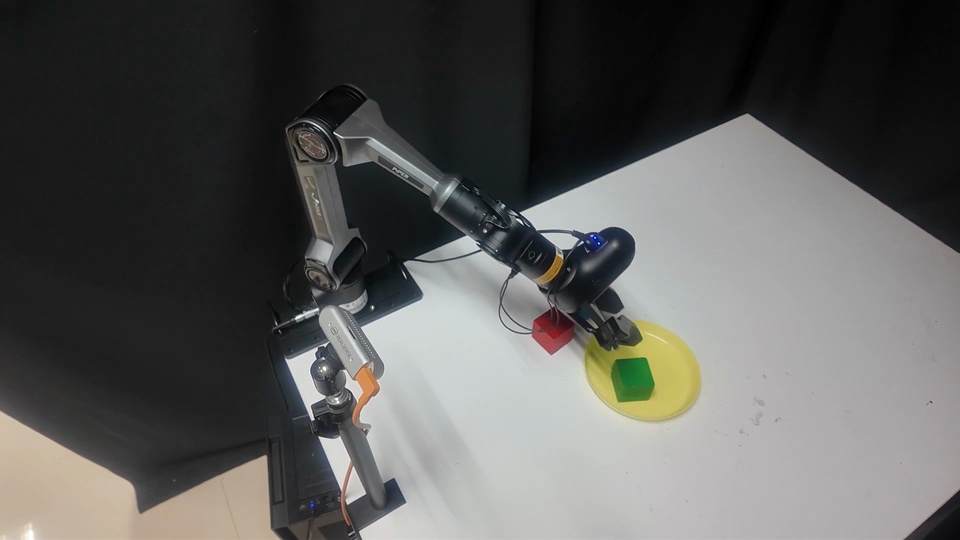} & \includegraphics[width=\linewidth]{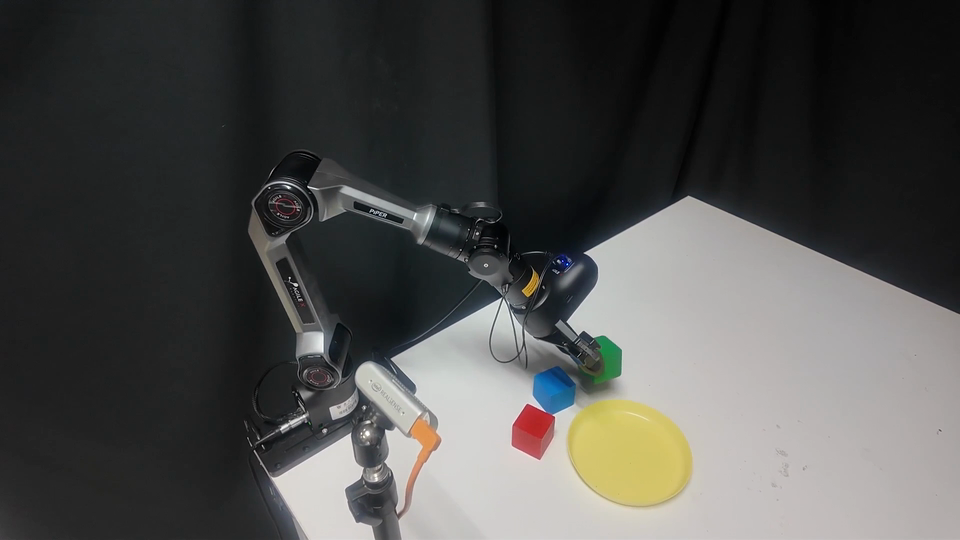} \\
\end{tabular}
\endgroup

    \begingroup{}
    \caption{\textbf{Real-world block placement at matched timestamps.}
    AVATAR (left) and dense inference (right) on the AgileX Piper arm.
}
    \label{fig:real-robot-demos}
    \endgroup{}
\end{figure}

\begin{table}[t]
    \centering
    \begingroup{}
    \small
    \setlength{\tabcolsep}{3.5pt}
    \renewcommand{\arraystretch}{1.06}
    \begin{tabular}{llrr}
        \toprule
        Policy & Method & Success (\%) & Speedup \\
        \midrule
        \multirow{4}{*}{$\pi_{0.5}$}
        & Dense & 68.3 & 1.00$\times$ \\
        & EfficientVLA & 51.7 & 3.15$\times$ \\
        & BAC & 61.7 & 4.24$\times$ \\
        \rowcolor{rowgray}\cellcolor{white}
        & \textbf{AVATAR} & 66.7 & $\mathbf{5.38\times}$ \\
        \midrule
        \multirow{4}{*}{FastWAM}
        & Dense & 73.3 & 1.00$\times$ \\
        & EfficientVLA & 58.3 & 2.94$\times$ \\
        & BAC & 65.0 & 4.09$\times$ \\
        \rowcolor{rowgray}\cellcolor{white}
        & \textbf{AVATAR} & 71.7 & $\mathbf{5.21\times}$ \\
        \midrule
        \multirow{4}{*}{ImageWAM}
        & Dense & 78.3 & 1.00$\times$ \\
        & EfficientVLA & 63.3 & 3.26$\times$ \\
        & BAC & 71.7 & 4.11$\times$ \\
        \rowcolor{rowgray}\cellcolor{white}
        & \textbf{AVATAR} & 80.0 & $\mathbf{5.02\times}$ \\
        \bottomrule
    \end{tabular}
    \caption{\textbf{Real-world results on \emph{Place Blocks on Plates}.}
    Success rates over 60 trials per method and policy, and speedup relative
    to dense inference, are measured on the AgileX Piper arm equipped with
an external scene camera and a wrist-mounted camera.}
    \label{tab:real-robot-task}
    \endgroup{}
\end{table}

\begin{table*}[t]
    \centering
    \small
    \renewcommand{\arraystretch}{1.02}
    \setlength{\tabcolsep}{3pt}
    \definecolor{ablationlight}{gray}{0.96}
    \definecolor{ablationdark}{gray}{0.88}
    \newcolumntype{Q}{>{\raggedleft\arraybackslash\leavevmode}X}

\begin{tabularx}{\textwidth}{ll*{6}{Q}}
        \toprule
        & & \multicolumn{3}{c}{RoboTwin 2.0}
        & \multicolumn{3}{c}{LIBERO} \\
        \cmidrule(lr){3-5}
        \cmidrule(lr){6-8}
        Policy
        & Configuration
        & Avg.\ (\%)
        & Lat.\ (ms)
        & Speedup
        & Avg.\ (\%)
        & Lat.\ (ms)
        & Speedup \\
        \midrule

        & Dense
        & 79.7 & 196.6 & 1.00$\times$
        & 97.1 & 188.9 & 1.00$\times$ \\
        & Fixed integration
        & 71.6 & 84.9 & 2.32$\times$
        & 95.8 & 81.3 & 2.32$\times$ \\
        \rowcolor{ablationlight}\cellcolor{white}
        & Adaptive integration
        & 79.2 & 80.6 & 2.44$\times$
        & 96.0 & 79.0 & 2.39$\times$ \\
        \rowcolor{rowgray}\cellcolor{white}
        & + cross-chunk reuse
        & 78.7 & 61.3 & 3.21$\times$
        & 97.5 & 56.5 & 3.34$\times$ \\
        \rowcolor{ablationdark}\cellcolor{white}\multirow{-5}{*}{$\pi_{0.5}$~\citep{black2025pi05}}
        & + within-chunk reuse
        & 78.9 & 37.5 & 5.24$\times$
        & 96.2 & 33.3 & 5.67$\times$ \\
        \midrule

        & Dense
        & 91.4 & 364.7 & 1.00$\times$
        & 97.2 & 325.0 & 1.00$\times$ \\
        & Fixed integration
        & 86.3 & 154.0 & 2.37$\times$
        & 96.3 & 142.4 & 2.28$\times$ \\
        \rowcolor{ablationlight}\cellcolor{white}
        & Adaptive integration
        & 91.8 & 146.4 & 2.49$\times$
        & 97.4 & 139.6 & 2.33$\times$ \\
        \rowcolor{rowgray}\cellcolor{white}
        & + cross-chunk reuse
        & 90.0 & 82.2 & 4.44$\times$
        & 96.9 & 71.2 & 4.56$\times$ \\
        \rowcolor{ablationdark}\cellcolor{white}\multirow{-5}{*}{FastWAM~\citep{yuan2026fastwam}}
        & + within-chunk reuse
        & 90.2 & 65.8 & 5.54$\times$
        & 97.5 & 57.7 & 5.63$\times$ \\
        \midrule

        & Dense
        & 92.1 & 143.4 & 1.00$\times$
        & 97.6 & 162.8 & 1.00$\times$ \\
        & Fixed integration
        & 89.7 & 68.9 & 2.08$\times$
        & 96.4 & 72.9 & 2.23$\times$ \\
        \rowcolor{ablationlight}\cellcolor{white}
        & Adaptive integration
        & 91.8 & 65.0 & 2.21$\times$
        & 98.0 & 71.7 & 2.27$\times$ \\
        \rowcolor{rowgray}\cellcolor{white}
        & + cross-chunk reuse
        & 91.3 & 49.8 & 2.88$\times$
        & 97.7 & 51.0 & 3.19$\times$ \\
        \rowcolor{ablationdark}\cellcolor{white}\multirow{-5}{*}{ImageWAM~\citep{wam2026}}
        & + within-chunk reuse
        & 91.2 & 29.0 & 4.94$\times$
        & 97.2 & 33.0 & 4.93$\times$ \\
        \bottomrule
    \end{tabularx}
    \caption{
        \textbf{Component ablation on RoboTwin 2.0 and LIBERO.}
        We separately evaluate fixed and adaptive integration schedules,
        cross-chunk reuse, and within-chunk reuse against matched dense
        references.
}
    \label{tab:ablation}
\end{table*}

\begin{figure}[!t]
    \centering
    \includegraphics[width=\columnwidth]{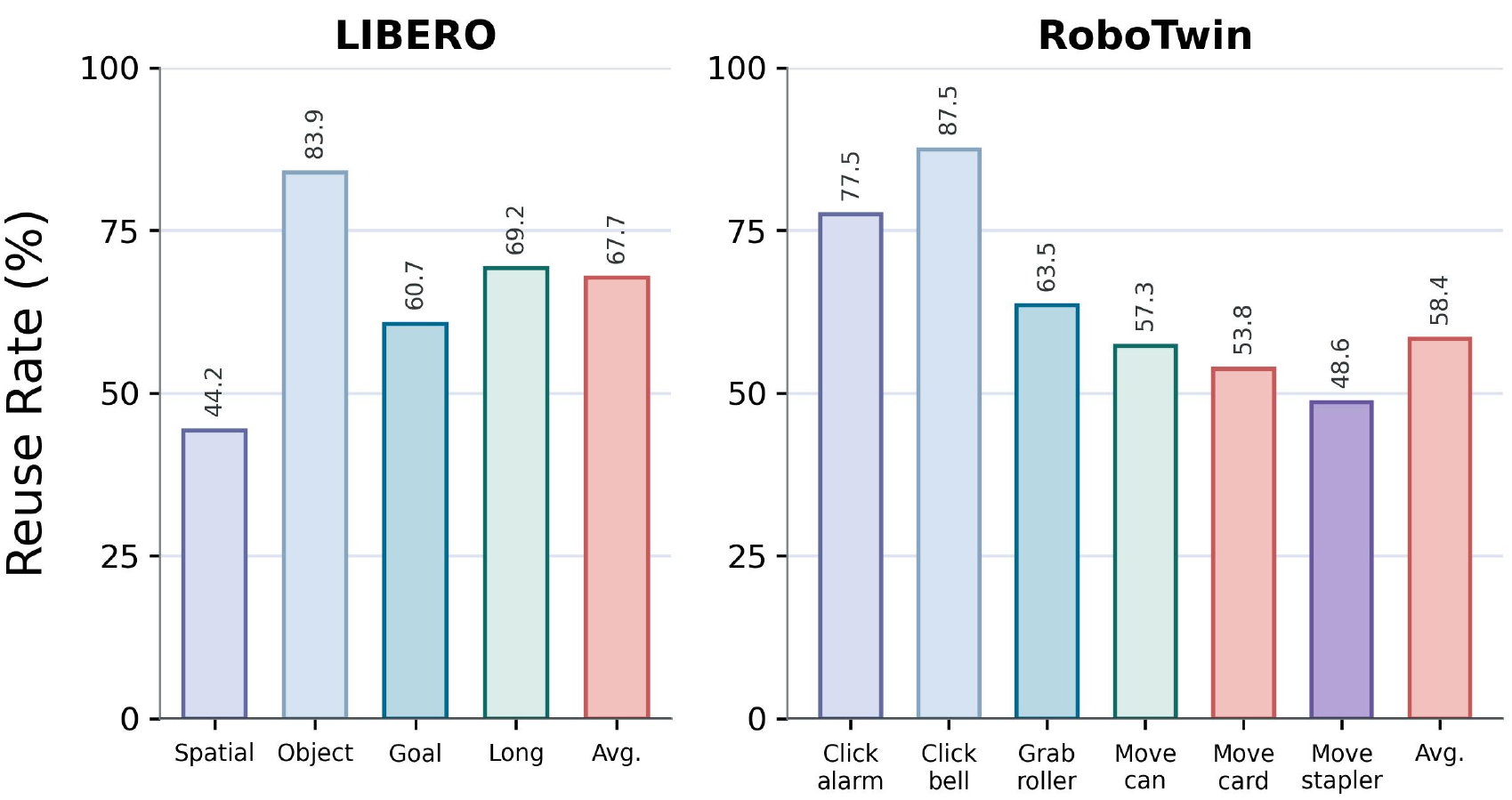}
    \caption{
        \textbf{Cross-chunk reuse rates across benchmarks and tasks.}
        The bars report the fraction of temporally aligned overlap predictions
        accepted by the first-step compatibility gate and reused from the preceding
        chunk.
}
    \label{fig:cross-chunk-reuse-rate}
\end{figure}

\subsection{Evaluation Settings}
\label{sec:exp-setup}

\noindent\textbf{Models and benchmarks.}
We evaluate AVATAR on three flow-based action policies spanning VLA and WAM
architectures. The VLA group contains $\pi_{0.5}$~\citep{black2025pi05};
the WAM group contains FastWAM~\citep{yuan2026fastwam} and
ImageWAM~\citep{wam2026}.
On LIBERO~\citep{liu2023libero}, we evaluate all four official suites, comprising 40 tasks in total, with 50 rollouts per task. On RoboTwin 2.0~\citep{chen2025robotwin}, we evaluate 50 bimanual manipulation tasks under both clean and randomized conditions, with 100 trials per task in each condition. All methods use identical initial states and evaluation seeds.
We report benchmark-level comparisons below; extended task-group-specific
refinement and probe-signal analyses appear in Appendix~\ref{app:results}.

\noindent\textbf{Implementation details and metrics.}
We retain each policy's released checkpoint, observation and language
processing pipelines, action normalization statistics, action horizon, and
native integration schedule, modifying only inference-time allocation and
reuse of vector-field evaluations. Dense inference uses the full integration schedule. For
EfficientVLA~\citep{yang2025efficientvla} and BAC~\citep{ji2026bac}, we use
the official implementations and apply their cache schedules to the same
action-generation modules accelerated by AVATAR. We report task success, action-policy latency, and speedup relative
to dense inference. Action-policy latency (Policy Lat.) covers action
generation per replanning cycle, including fresh or partial Action Expert
evaluations and all routing and cache-management overhead, while excluding
the surrounding conditioning pipeline and environment stepping. End-to-end
inference latency additionally includes conditioning computation. The
simulation action-policy measurements use batch size one and explicit CUDA
synchronization on an NVIDIA RTX 6000 Ada GPU. The inference latency results
use a unified PyTorch implementation without compilation acceleration.
Policy-specific evaluation and acceleration settings are provided in
Appendix~\ref{app:eval-protocol}.

\subsection{Main Results}
\label{sec:main-results}

\noindent\textbf{RoboTwin 2.0.}
The RoboTwin 2.0 results in Table~\ref{tab:main-results} show that AVATAR
consistently reduces inference latency across all three evaluated policies
while maintaining performance close to dense inference. Across
$\pi_{0.5}$, FastWAM, and ImageWAM, the average success differs from dense
inference by at most 1.2 percentage points, while AVATAR achieves
$4.94$--$5.54\times$ action-generation speedup and
$2.06$--$2.18\times$ end-to-end inference speedup. For all
three policies, AVATAR also achieves higher average success,
substantially lower latency, and greater end-to-end speedup than
the matched EfficientVLA and BAC baselines. These results
show that AVATAR remains effective under the distinct task distribution and
evaluation protocol of RoboTwin 2.0.

\noindent\textbf{LIBERO.}
Table~\ref{tab:main-results} shows a consistent trend on LIBERO. AVATAR keeps
the average success within 0.9 percentage points of dense inference, with a
slight improvement on FastWAM, while achieving
$4.93$--$5.67\times$ action-generation speedup and
$2.05$--$2.17\times$ end-to-end inference speedup. Compared with the matched EfficientVLA and BAC
baselines, it provides substantially larger acceleration
in both action generation and end-to-end inference while maintaining
comparable task success. Together with the RoboTwin 2.0 results,
these findings indicate that the computation regularities exploited by AVATAR
are not specific to one model or benchmark, but generalize across VLA and WAM
architectures, manipulation tasks, and evaluation conditions.

\begingroup{}
\noindent\textbf{Real-world manipulation.}
\label{sec:real-robot}
To evaluate AVATAR beyond simulation, we deploy the three base policies,
$\pi_{0.5}$, FastWAM, and ImageWAM, on an AgileX Piper arm equipped with
an external scene camera and a wrist-mounted camera. We evaluate
\emph{Place Blocks on Plates} and compare AVATAR with dense inference,
EfficientVLA, and BAC. Figure~\ref{fig:real-robot-demos} illustrates
representative task executions with AVATAR and dense inference.
Table~\ref{tab:real-robot-task} reports task success and speedup for each
policy, with 60 trials per method and policy. AVATAR achieves
$5.02$--$5.38\times$ speedup across all three policies, while task success
differs from the corresponding dense reference by only one successful trial,
with a slight improvement on ImageWAM. For all three policies, AVATAR also
achieves higher success and greater speedup than the matched EfficientVLA
and BAC baselines. These results extend the trend observed in simulation
to physical manipulation, where AVATAR reduces inference computation while
maintaining task success close to dense inference.
\endgroup{}

\subsection{Integration-Time and Action-Time Analysis}
\label{sec:integration-analysis}
\noindent\textbf{Integration Time.}
The integration trajectories exhibit a characteristic two-stage pattern:
an early near-linear phase followed by nonlinear late refinement
(Figure~\ref{fig:anas1} (a)). This temporal asymmetry makes early
vector-field predictions more amenable to reuse, while reserving fresh
evaluations for the later refinement stage.

Meanwhile, refinement demand varies substantially across replanning cycles
and tends to increase around gripper-state transitions
(Figure~\ref{fig:anas}(b)). We therefore define the offline refinement
demand of a chunk as the average dissimilarity between adjacent vector-field
predictions over the remaining integration trajectory, and use the standard
deviation of its first-step gripper-velocity profile as a training-free online
proxy. After partitioning chunks into low- and high-refinement classes using a
calibrated threshold, this probe accurately identifies difficult chunks
(Figure~\ref{fig:anas1} (b)), enabling AVATAR to determine the
fresh-evaluation budget before completing the full integration trajectory.

To assess whether this predictive signal is specific to the gripper dimension,
we further compare probes constructed from the standard deviation of each
action dimension. The gripper-based probe substantially outperforms all
translation and rotation dimensions in Pearson correlation, average precision,
and F1 score (Figure~\ref{fig:anas1} (c)). Taken together, these
results establish the first-step gripper statistic as an effective signal for
cycle-adaptive integration-time allocation.

\noindent\textbf{Action Time.}
Along action time, redundancy appears at two complementary scales. Within a
chunk, neighboring action positions become increasingly similar during later
integration steps, precisely when adjacent-step similarity along integration
time begins to decline (Figure~\ref{fig:anas}(c)). This complementary pattern
supports fine-grained reuse across nearby action tokens. Across consecutive
chunks, temporally aligned overlap positions remain highly similar throughout
most of the integration trajectory, with first-step similarity often
persisting into later steps (Figure~\ref{fig:anas}(d)). This provides the basis
for cross-chunk reuse, while requiring a compatibility gate to account for
changes in the conditioning context. Figure~\ref{fig:cross-chunk-reuse-rate} further shows consistently high
cross-chunk reuse rates across both benchmarks, with substantial variation
across suites and tasks. This variation highlights that cross-chunk redundancy
is substantial but task-dependent, motivating compatibility-gated reuse rather
than unconditional temporal copying.

\subsection{Ablation Studies}
\label{sec:ablation}

\noindent\textbf{Adaptive integration.}
Table~\ref{tab:ablation} shows that a fixed integration-time schedule reduces
latency, but can noticeably degrade task success, particularly on RoboTwin
2.0. In contrast, adaptive integration allocates evaluations according to the
refinement demand of each replanning cycle and consistently improves both
success and latency over the fixed schedule across all policies and
benchmarks. It keeps average success within 1.1 percentage points of dense
inference while achieving $2.21$--$2.49\times$ speedup. These results show
that cycle-specific allocation achieves a better success–latency trade-off than a fixed cache schedule.
Additional reduced-step dense-sampling comparisons in Table~\ref{tab:uniform_sampling} (Appendix~\ref{app:results}) examine whether simply shortening the integration schedule provides the same trade-off.

\noindent\textbf{Action-time reuse.}
Cross- and within-chunk reuse further reduce latency by exploiting distinct
forms of redundancy along action time. Cross-chunk reuse transfers validated
predictions between temporally aligned positions in consecutive chunks,
achieving $2.88$--$4.56\times$ speedup while keeping success within
1.4 percentage points of dense inference. Within-chunk reuse exploits local
similarity among neighboring action positions and provides the strongest
acceleration, reaching $4.93$--$5.67\times$ speedup while keeping success
within 1.2 percentage points of dense inference. Together, these results show
that action-time reuse complements adaptive integration by removing
redundancy both within individual chunks and across replanning cycles.

\section{Conclusion}
\label{sec:conclusion}

In this paper, we identify structured but highly non-uniform computational
redundancy across the integration-time and action-time dimensions of
flow-based action inference.
Building on this
insight, we presented AVATAR, a training-free adaptive caching framework that
uses the mandatory first vector-field evaluation to estimate cycle-specific
refinement demand, concentrates fresh evaluations on informative late steps,
and reuses compatible predictions within and across action chunks. Across $\pi_{0.5}$, FastWAM, and ImageWAM on RoboTwin 2.0 and LIBERO,
AVATAR achieves $4.93$--$5.67\times$ action-generation speedup
and $2.05$--$2.18\times$ end-to-end inference speedup while
maintaining task success comparable to dense inference.
On the physical AgileX Piper block-placement task, AVATAR achieves
$5.02$--$5.38\times$ speedup across all three policies, with task success
differing from dense inference by only one trial out of 60.
 It also consistently
achieves lower latency than prior acceleration methods with comparable task success. The DexJoCo hand-joint study further suggests that
first-step action dynamics can guide refinement allocation beyond
conventional gripper representations.
These results demonstrate that adaptive allocation across
integration time and action time offers an effective and generalizable approach
to accelerating flow-based robotic control without additional training.

\section*{Acknowledgements}

This work is supported in part by National Natural Science Foundation of China (62276128, 62192783), Jiangsu Science and Technology Major Project (BG2024031), the Fundamental Research Funds for the Central Universities(KG202514) and the Collaborative Innovation Center of Novel Software Technology and Industrialization.

\bibliography{main}

@article{chi2023diffusion,
  title   = {Diffusion Policy: Visuomotor Policy Learning via Action Diffusion},
  author  = {Chi, Cheng and Xu, Zhenjia and Feng, Siyuan and Cousineau, Eric and Du, Yilun and Burchfiel, Benjamin and Tedrake, Russ and Song, Shuran},
  journal = {The International Journal of Robotics Research},
  year    = {2023}
}

@inproceedings{lipman2023flowmatch,
  title     = {Flow Matching for Generative Modeling},
  author    = {Lipman, Yaron and Chen, Ricky T. Q. and Ben-Hamu, Heli and Nickel, Maximilian and Le, Matt},
  booktitle = {International Conference on Learning Representations},
  year      = {2023}
}

@article{liu2026sego,
  title={SeGo-WAM: Does Action Need Appearance? Semantics and Geometry Suffice},
  author={Liu, Yu and Zhang, Jialiang and Lin, Haitao and Cai, Ziyi and Bao, Yanqi and Huang, Zhitong and Zhang, He and Wang, Shuo and Fan, Zipei and Zhang, Jingbo},
  journal={arXiv preprint arXiv:2611.35609},
  year={2026}
}

@inproceedings{action_chunking,
  title     = {Learning Fine-Grained Bimanual Manipulation with Low-Cost Hardware},
  author    = {Zhao, Tony Z. and Kumar, Vikash and Levine, Sergey and Finn, Chelsea},
  booktitle = {Robotics: Science and Systems},
  year      = {2023}
}

@inproceedings{wang2025onedp,
  title     = {One-Step Diffusion Policy: Fast Visuomotor Policies via Diffusion Distillation},
  author    = {Wang, Zhendong and Li, Zhaoshuo and Mandlekar, Ajay and Xu, Zhenjia and Fan, Jiaojiao and Narang, Yashraj and Fan, Linxi and Zhu, Yuke and Balaji, Yogesh and Zhou, Mingyuan and Liu, Ming-Yu and Zeng, Yu},
  booktitle = {International Conference on Machine Learning},
  year      = {2025}
}

@inproceedings{prasad2024consistency,
  title     = {Consistency Policy: Accelerated Visuomotor Policies via Consistency Distillation},
  author    = {Prasad, Aaditya and Lin, Kevin and Wu, Jimmy and Zhou, Linqi and Bohg, Jeannette},
  booktitle = {Robotics: Science and Systems},
  year      = {2024}
}

@inproceedings{zhou2024vdd,
  title     = {Variational Distillation of Diffusion Policies into Mixture of Experts},
  author    = {Zhou, Hongyi and Blessing, Denis and Li, Ge and Celik, Onur and Jia, Xiaogang and Neumann, Gerhard and Lioutikov, Rudolf},
  booktitle = {Advances in Neural Information Processing Systems},
  year      = {2024}
}

@inproceedings{hoeg2025streaming,
  title     = {Streaming Diffusion Policy: Fast Policy Synthesis with Variable Noise Diffusion Models},
  author    = {H{\o}eg, Sigmund H. and Du, Yilun and Egeland, Olav},
  booktitle = {IEEE International Conference on Robotics and Automation},
  year      = {2025}
}

@misc{chen2025rnrdp,
  title         = {Responsive Noise-Relaying Diffusion Policy: Responsive and Efficient Visuomotor Control},
  author        = {Chen, Zhuoqun and Yuan, Xiu and Mu, Tongzhou and Su, Hao},
  year          = {2025},
  eprint        = {2502.12724},
  archivePrefix = {arXiv},
  primaryClass  = {cs.RO}
}

@misc{chen2025falcon,
  title         = {Falcon: Fast Visuomotor Policies via Partial Denoising},
  author        = {Chen, Haojun and Liu, Minghao and Ma, Chengdong and Ma, Xiaojian and Ma, Zailin and Wu, Huimin and Chen, Yuanpei and Zhong, Yifan and Wang, Mingzhi and Li, Qing and Yang, Yaodong},
  year          = {2025},
  eprint        = {2503.00339},
  archivePrefix = {arXiv},
  primaryClass  = {cs.RO}
}

@misc{yang2025efficientvla,
  title         = {{EfficientVLA}: Training-Free Acceleration and Compression for Vision-Language-Action Models},
  author        = {Yang, Yantai and Wang, Yuhao and Wen, Zichen and Luo, Zhongwei and Zou, Chang and Zhang, Zhipeng and Wen, Chuan and Zhang, Linfeng},
  year          = {2025},
  eprint        = {2506.10100},
  archivePrefix = {arXiv},
  primaryClass  = {cs.RO}
}

@inproceedings{black2025pi0,
  title     = {$\pi_0$: A Vision-Language-Action Flow Model for General Robot Control},
  author    = {Black, Kevin and Brown, Noah and Driess, Danny and Esmail, Adnan and Equi, Michael and Finn, Chelsea and Fusai, Niccolo and Groom, Lachy and Hausman, Karol and Ichter, Brian and others},
  booktitle = {Robotics: Science and Systems},
  year      = {2025}
}

@misc{black2025pi05,
  title         = {$\pi_{0.5}$: A Vision-Language-Action Model with Open-World Generalization},
  author        = {{Physical Intelligence} and Black, Kevin and Brown, Noah and Darpinian, James and Dhabalia, Karan and Driess, Danny and Esmail, Adnan and Equi, Michael and Finn, Chelsea and Fusai, Niccolo and others},
  year          = {2025},
  eprint        = {2504.16054},
  archivePrefix = {arXiv},
  primaryClass  = {cs.RO}
}

@misc{bjorck2025gr00t,
  title         = {{GR00T N1}: An Open Foundation Model for Generalist Humanoid Robots},
  author        = {Bjorck, Johan and Casta{\~n}eda, Fernando and Cherniadev, Nikita and Da, Xingye and Ding, Runyu and Fan, Linxi and Fang, Yu and Fox, Dieter and Hu, Fengyuan and Huang, Spencer and others},
  year          = {2025},
  eprint        = {2503.14734},
  archivePrefix = {arXiv},
  primaryClass  = {cs.RO}
}

@misc{zheng2026xvla,
  title         = {{X-VLA}: Soft-Prompted Transformer as Scalable Cross-Embodiment Vision-Language-Action Model},
  author        = {Zheng, Jinliang and Li, Jianxiong and Wang, Zhihao and Liu, Dongxiu and Kang, Xirui and Feng, Yuchun and Zheng, Yinan and Zou, Jiayin and Chen, Yilun and Zeng, Jia and others},
  year          = {2025},
  eprint        = {2510.10274},
  archivePrefix = {arXiv},
  primaryClass  = {cs.RO}
}

@misc{zhang2025digflow,
  title         = {{DiG-Flow}: Discrepancy-Guided Flow Matching for Robust {VLA} Models},
  author        = {Zhang, Wanpeng and Wang, Ye and Luo, Hao and Yuan, Haoqi and Feng, Yicheng and Zheng, Sipeng and Jin, Qin and Lu, Zongqing},
  year          = {2025},
  eprint        = {2512.01715},
  archivePrefix = {arXiv},
  primaryClass  = {cs.RO}
}

@article{shukor2025smolvla,
  title   = {{SmolVLA}: A Vision-Language-Action Model for Affordable and Efficient Robotics},
  author  = {Shukor, Mustafa and Aubakirova, Dana and Capuano, Francesco and Kooijmans, Pepijn and Palma, Steven and Zouitine, Adil and Aractingi, Michel and Pascal, Caroline and Russi, Martino and Marafioti, Andres and others},
  journal = {arXiv preprint arXiv:2506.01844},
  year    = {2025}
}

@misc{wam2026,
  title         = {World Action Models are Zero-shot Policies},
  author        = {Ye, Seonghyeon and Ge, Yunhao and Zheng, Kaiyuan and Gao, Shenyuan and Yu, Sihyun and Kurian, George and Indupuru, Suneel and Tan, You Liang and Zhu, Chuning and Xiang, Jiannan and others},
  year          = {2026},
  eprint        = {2602.15922},
  archivePrefix = {arXiv},
  primaryClass  = {cs.RO}
}

@misc{bi2025motusunifiedlatentaction,
  title         = {Motus: A Unified Latent Action World Model},
  author        = {Bi, Hongzhe and Tan, Hengkai and Xie, Shenghao and Wang, Zeyuan and Huang, Shuhe and Liu, Haitian and Zhao, Ruowen and Feng, Yao and Xiang, Chendong and Rong, Yinze and Zhao, Hongyan and Liu, Hanyu and Su, Zhizhong and Ma, Lei and Su, Hang and Zhu, Jun},
  year          = {2025},
  eprint        = {2512.13030},
  archivePrefix = {arXiv},
  primaryClass  = {cs.CV},
  url           = {https://arxiv.org/abs/2512.13030}
}

@misc{yuan2026fastwam,
  title         = {Fast-WAM: Do World Action Models Need Test-time Future Imagination?},
  author        = {Yuan, Tianyuan and Dong, Zibin and Liu, Yicheng and Zhao, Hang},
  year          = {2026},
  eprint        = {2603.16666},
  archivePrefix = {arXiv},
  primaryClass  = {cs.RO}
}

@misc{li2026lingbotva,
  title         = {Causal World Modeling for Robot Control},
  author        = {Li, Lin and Zhang, Qihang and Luo, Yiming and Yang, Shuai and Wang, Ruilin and Han, Fei and Yu, Mingrui and Gao, Zelin and Xue, Nan and Zhu, Xing and Shen, Yujun and Xu, Yinghao},
  year          = {2026},
  eprint        = {2601.21998},
  archivePrefix = {arXiv},
  primaryClass  = {cs.CV}
}

@misc{ye2026gigaworldpolicy,
  title         = {{GigaWorld-Policy}: An Efficient Action-Centered World--Action Model},
  author        = {Ye, Angen and Wang, Boyuan and Ni, Chaojun and Huang, Guan and Zhao, Guosheng and Li, Hao and Li, Hengtao and Li, Jie and Lv, Jindi and Liu, Jingyu and others},
  year          = {2026},
  eprint        = {2603.17240},
  archivePrefix = {arXiv},
  primaryClass  = {cs.RO}
}

@misc{yu2026maskwam,
  title         = {{MaskWAM}: Unifying Mask Prompting and Prediction for World-Action Models},
  author        = {Yu, Hanyang and Lin, Haitao and Zhang, Jingbo and Zhang, Wenyao and Gu, Chenghao and Li, Heng and Tan, Ping},
  year          = {2026},
  eprint        = {2606.13515},
  archivePrefix = {arXiv},
  primaryClass  = {cs.RO}
}

@inproceedings{ma2024deepcache,
  title     = {{DeepCache}: Accelerating Diffusion Models for Free},
  author    = {Ma, Xinyin and Fang, Gongfan and Wang, Xinchao},
  booktitle = {IEEE/CVF Conference on Computer Vision and Pattern Recognition},
  year      = {2024}
}

@misc{selvaraju2024fora,
  title         = {{FORA}: Fast-Forward Caching in Diffusion Transformer Acceleration},
  author        = {Selvaraju, Pratheba and Ding, Tianyu and Chen, Tianyi and Zharkov, Ilya and Liang, Luming},
  year          = {2024},
  eprint        = {2407.01425},
  archivePrefix = {arXiv},
  primaryClass  = {cs.CV}
}

@inproceedings{ma2024learningtocache,
  title     = {Learning-to-Cache: Accelerating Diffusion Transformer via Layer Caching},
  author    = {Ma, Xinyin and Fang, Gongfan and Mi, Michael Bi and Wang, Xinchao},
  booktitle = {Advances in Neural Information Processing Systems},
  year      = {2024}
}

@misc{chen2024delta,
  title         = {{$\Delta$-DiT}: A Training-Free Acceleration Method Tailored for Diffusion Transformers},
  author        = {Chen, Pengtao and Shen, Mingzhu and Ye, Peng and Cao, Jianjian and Tu, Chongjun and Bouganis, Christos-Savvas and Zhao, Yiren and Chen, Tao},
  year          = {2024},
  eprint        = {2406.01125},
  archivePrefix = {arXiv},
  primaryClass  = {cs.CV}
}

@inproceedings{adaflow,
  title     = {{AdaFlow}: Imitation Learning with Variance-Adaptive Flow-Based Policies},
  author    = {Hu, Xixi and Liu, Bo and Liu, Xingchao and Liu, Qiang},
  booktitle = {Advances in Neural Information Processing Systems},
  year      = {2024}
}

@inproceedings{liu2025teacache,
  title     = {Timestep Embedding Tells: It's Time to Cache for Video Diffusion Model},
  author    = {Liu, Feng and Zhang, Shiwei and Wang, Xiaofeng and Wei, Yujie and Qiu, Haonan and Zhao, Yuzhong and Zhang, Yingya and Ye, Qixiang and Wan, Fang},
  booktitle = {IEEE/CVF Conference on Computer Vision and Pattern Recognition},
  year      = {2025}
}

@inproceedings{kahatapitiya2024adacache,
  title     = {Adaptive Caching for Faster Video Generation with Diffusion Transformers},
  author    = {Kahatapitiya, Kumara and Liu, Haozhe and He, Sen and Liu, Ding and Jia, Menglin and Zhang, Chenyang and Ryoo, Michael S. and Xie, Tian},
  booktitle = {IEEE/CVF International Conference on Computer Vision},
  year      = {2025}
}

@inproceedings{zou2025toca,
  title     = {Accelerating Diffusion Transformers with Token-wise Feature Caching},
  author    = {Zou, Chang and Liu, Xuyang and Liu, Ting and Huang, Siteng and Zhang, Linfeng},
  booktitle = {International Conference on Learning Representations},
  year      = {2025}
}

@misc{luan2026snapflow,
  title         = {SnapFlow: One-Step Action Generation for Flow-Matching {VLA}s via Progressive Self-Distillation},
  author        = {Luan, Wuyang and Li, Junhui and Zhao, Weiguang and Zhang, Wenjian and Wu, Tieru and Ma, Rui},
  year          = {2026},
  eprint        = {2604.05656},
  archivePrefix = {arXiv},
  primaryClass  = {cs.RO}
}

@inproceedings{chun2025dasip,
  title     = {Dynamic Test-Time Compute Scaling in Control Policy: Difficulty-Aware Stochastic Interpolant Policy},
  author    = {Chun, Inkook and Lee, Seungjae and Albergo, Michael S. and Xie, Saining and Vanden-Eijnden, Eric},
  booktitle = {Advances in Neural Information Processing Systems},
  year      = {2025}
}

@inproceedings{ji2026bac,
  title     = {Block-wise Adaptive Caching for Accelerating Diffusion Policy},
  author    = {Ji, Kangye and Meng, Yuan and Cui, Hanyun and Li, Ye and Zhou, Jianbo and Hua, Shengjia and Chen, Lei and Wang, Zhi},
  booktitle = {International Conference on Learning Representations},
  year      = {2026}
}

@misc{ji2026sparseactiongen,
  title         = {Sparse {ActionGen}: Accelerating Diffusion Policy with Real-time Pruning},
  author        = {Ji, Kangye and Zhou, Jianbo and Meng, Yuan and Li, Ye and Cui, Hanyun and Wang, Zhi},
  year          = {2026},
  eprint        = {2601.12894},
  archivePrefix = {arXiv},
  primaryClass  = {cs.RO}
}

@misc{ji2026testtimesparsity,
  title         = {Test-time Sparsity for Extreme Fast Action Diffusion},
  author        = {Ji, Kangye and Meng, Yuan and Zhou, Jianbo and Li, Ye and Tang, Chen and Wang, Zhi},
  year          = {2026},
  eprint        = {2605.13316},
  archivePrefix = {arXiv},
  primaryClass  = {cs.CV}
}

@article{chen2025robotwin,
  title={Robotwin 2.0: A scalable data generator and benchmark with strong domain randomization for robust bimanual robotic manipulation},
  author={Chen, Tianxing and Chen, Zanxin and Chen, Baijun and Cai, Zijian and Liu, Yibin and Li, Zixuan and Liang, Qiwei and Lin, Xianliang and Ge, Yiheng and Gu, Zhenyu and others},
  journal={arXiv preprint arXiv:2506.18088},
  year={2025}
}

@inproceedings{liu2023libero,
  title     = {{LIBERO}: Benchmarking Knowledge Transfer for Lifelong Robot Learning},
  author    = {Liu, Bo and Zhu, Yifeng and Gao, Chongkai and Feng, Yihao and Liu, Qiang and Zhu, Yuke and Stone, Peter},
  booktitle = {Advances in Neural Information Processing Systems},
  year      = {2023}
}

@misc{zou2025duca,
  title         = {Rethinking Token-wise Feature Caching: Accelerating Diffusion Transformers with Dual Feature Caching},
  author        = {Zou, Chang and Zheng, Shikang and Zhang, Evelyn and Guo, Runlin and Xu, Haohang and Shi, Zhengyi and He, Conghui and Hu, Xuming and Zhang, Linfeng},
  year          = {2025},
  eprint        = {2412.18911},
  archivePrefix = {arXiv},
  primaryClass  = {cs.LG}
}

@inproceedings{lu2025toma,
  title     = {{ToMA}: Token Merge with Attention for Diffusion Models},
  author    = {Lu, Wenbo and Zheng, Shaoyi and Xia, Yuxuan and Wang, Shengjie},
  booktitle = {International Conference on Machine Learning},
  year      = {2025}
}

\clearpage
\appendix
\setcounter{secnumdepth}{1}
\counterwithin{equation}{section}
\counterwithin{figure}{section}
\counterwithin{table}{section}

\section{Evaluation and Settings}
\label{app:eval-protocol}

\subsection{Policy and Acceleration Settings}
\label{sec:policy-settings}

All three policies retain their native $K=10$ integration schedules.
LIBERO uses a 7-dimensional action representation, whereas RoboTwin 2.0
uses a 14-dimensional bimanual representation.
Let $H$ denote the predicted action horizon and $R$ the executed
prefix. The overlap is $O=H-R$, and $K H$ counts dense action-token
positions across all integration steps.
The $\pi_{0.5}$ experiments use the corresponding LeRobot evaluation
pipeline; ImageWAM and FastWAM use their native evaluation pipelines.

\begingroup{}
\noindent\textbf{ImageWAM.}
ImageWAM uses $H=16$ and $R=8$ on both benchmarks, yielding an overlap
of $O=8$ and a dense budget of $K H=160$ action-token positions.

\noindent\textbf{$\pi_{0.5}$.}
The action horizon is $H=50$, with $R=25$ on both benchmarks. The overlap
is therefore $O=25$, and dense inference evaluates $K H=500$ action-token
positions.

\noindent\textbf{FastWAM.}
FastWAM uses $H=32$, with $R=10$ on LIBERO and $R=24$ on RoboTwin 2.0.
The corresponding overlaps are $O=22$ and $O=8$, respectively, and the
dense budget is $K H=320$ action-token positions.
\endgroup{}

Dense inference evaluates every integration step. The fixed-integration
baseline uniformly subsamples the native schedule under a fixed
fresh-evaluation budget and reuses predictions at skipped steps.
In the compute-matched comparison, fixed integration uses four
fresh evaluations. Adaptive integration varies allocation across cycles,
with mean budgets of 3.8 on LIBERO and 3.9 on RoboTwin 2.0.
Adaptive integration uses the first-step gripper-velocity variation in
Eq.~\eqref{eq:gripper_std}; a policy-specific calibration mapping determines
the cycle-specific budget of fresh evaluations concentrated in late
refinement, as in Eq.~\eqref{eq:adaptive_step_set}.

\subsection{Token-Level Reuse Clarification}
\label{app:token-reuse}

\paragraph{Active-token attention.}
Let $P^c$ denote the conditioning-token prefix associated with $z^c$.
AVATAR gathers $X_{k,\mathcal A_{c,k}}^c$, concatenates the active action
tokens with $P^c$, and retains each anchor's original action-time positional
index. In a transformer block, the active action-token attention is
\begin{equation}
    O_{\mathcal A}^c
    =\operatorname{softmax}\!\left(
      \frac{Q_{\mathcal A}^c(K_{P^c\cup\mathcal A}^c)^\top}
           {\sqrt{d_{\mathrm{attn}}}}
      +M_{\mathcal A}^c
    \right)V_{P^c\cup\mathcal A}^c,
    \label{eq:active-token-attention}
\end{equation}
where $\mathcal A=\mathcal A_{c,k}$, $d_{\mathrm{attn}}$ is the attention
head dimension, and $Q$, $K$, and $V$ denote attention queries, keys, and
values, respectively. These attention values are distinct from the
action vector field $V_k^c$. Queries exist only for anchors; keys and values
come from the conditioning prefix and active anchors. The mask
$M_{\mathcal A}^c$ preserves the policy's prefix-visibility pattern while
removing non-anchor action rows and columns. Gathering before attention
implements this restricted operator without computing the non-anchor QKV
projections, attention rows, or MLP activations.

\paragraph{Full-horizon vector-field reconstruction.}
For an ordered anchor set $\mathcal A_{c,k}=\{a_1,\ldots,a_m\}$, define a
hard assignment matrix $G_{c,k}\in\{0,1\}^{H\times m}$ by
$G_{c,k}[h,j]=1$ exactly when $a_j=a_{c,k}(h)$. AVATAR scatters the partial
forward outputs back to the original action lattice:
\begin{equation}
    \widehat V_k^c
    =G_{c,k}\,\widetilde V_{k,\mathcal A_{c,k}}^c.
    \label{eq:anchor-scatter}
\end{equation}
Every action position then advances through Eq.~\eqref{eq:euler} using its
assigned vector field. This gather--active-attention--scatter construction
is related to representative-token reduction and expansion
\citep{lu2025toma}, but does not average source tokens, cache visual hidden
features or attention maps, or shorten the output action horizon. Token-wise
feature-caching methods such as ToCa and DuCa motivate selective computation
\citep{zou2025toca,zou2025duca}; here the reused quantity is instead the
current-step action vector field.

\paragraph{Cross-chunk routing.}
Accepted cross-chunk positions bypass the partial-attention path; only
rejected overlapping positions and new suffix positions participate in
within-chunk grouping. The dense-trace adjacent-token similarity analyses
in Fig.~\ref{fig:anas}(c) diagnose redundancy and are not
the runtime grouping rule, which uses the preceding latent action state.

\FloatBarrier
\section{Extended Experimental Results}
\label{app:results}

\subsection{Cross-Task and Cross-Embodiment Refinement Analysis}
\label{sec:extended-refinement}

\begin{figure*}[t]
    \centering
    \includegraphics[width=\textwidth]{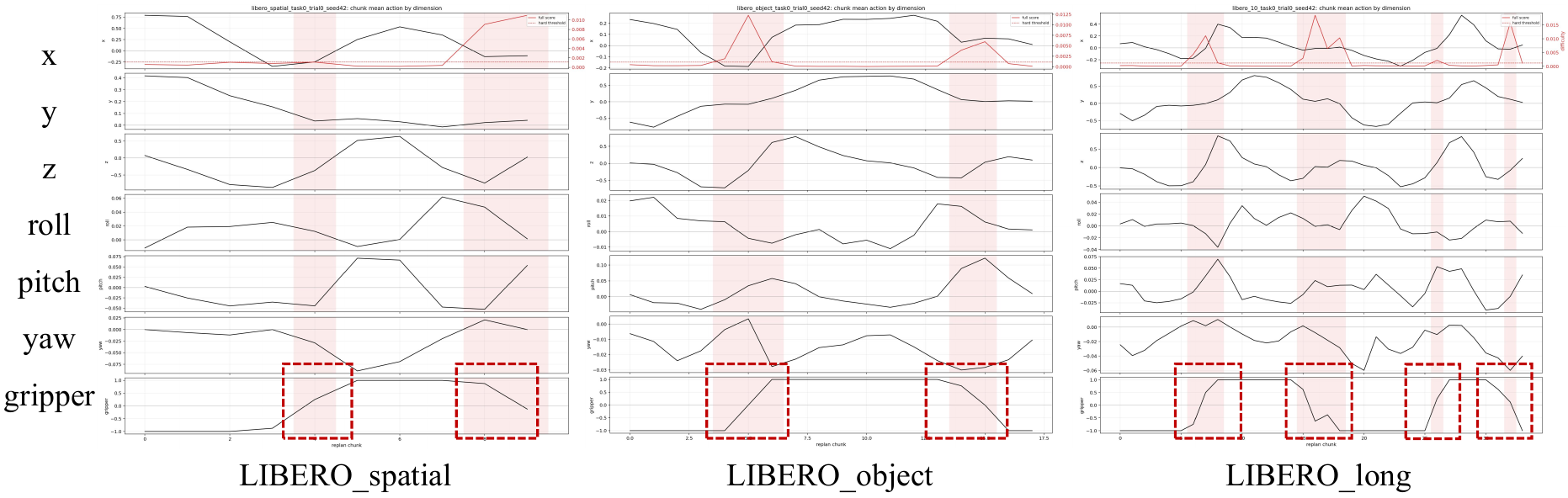}
    \caption{\textbf{Correspondence between gripper transitions and refinement
    demand on LIBERO.}
    Per-dimension action trajectories are shown for representative tasks from
    the LIBERO Spatial, Object, and Long suites. Black curves denote the
    trajectories of the Cartesian, rotational, and gripper action components.
    Red shaded regions indicate intervals with high offline refinement demand,
    while red dashed boxes highlight pronounced changes in the gripper command.
    Across tasks with different motion patterns and interaction horizons,
    high-refinement intervals frequently align with gripper opening or closing
    transitions, supporting the gripper-based signal as an indicator of
    interaction-sensitive refinement demand.}
    \label{fig:libero-gripper-refinement}
\end{figure*}

\begin{figure*}[t]
    \centering
    \includegraphics[width=\textwidth]{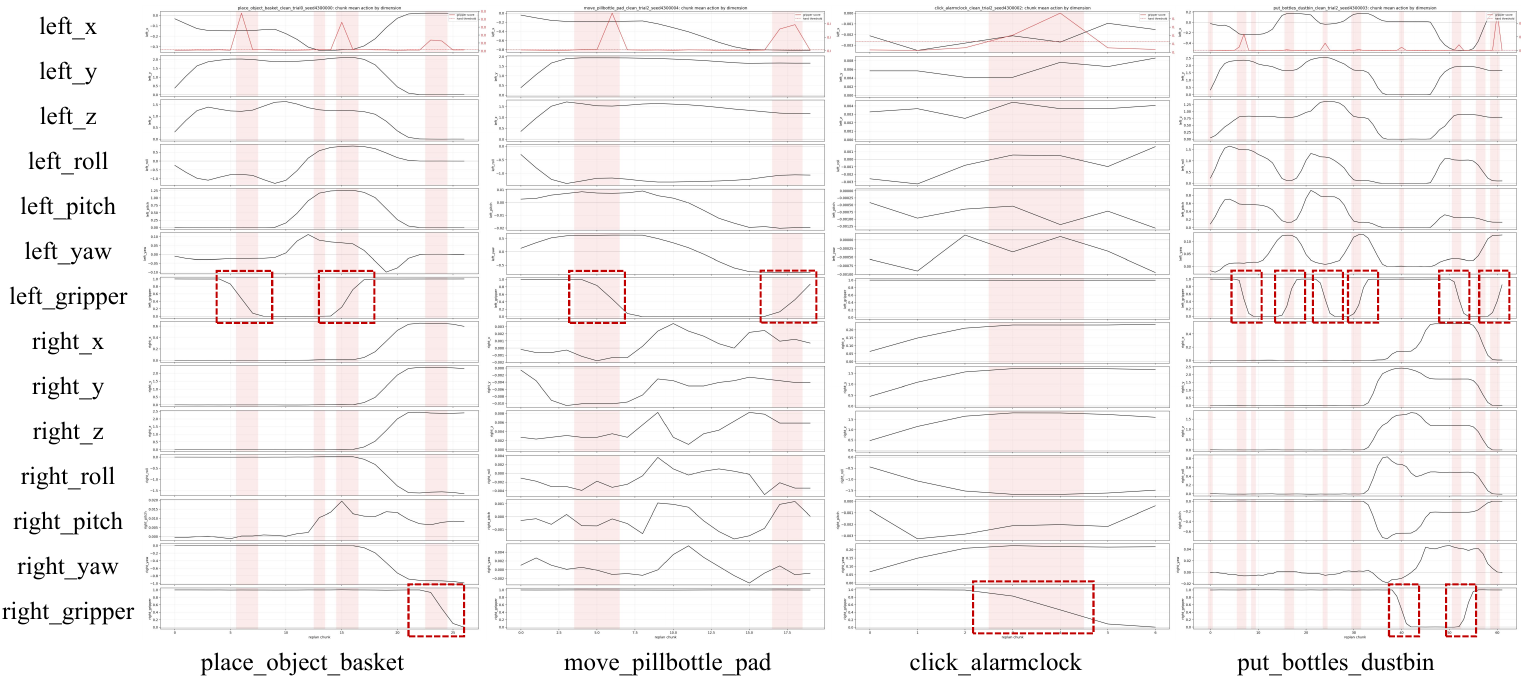}
    \caption{\textbf{Cross-embodiment consistency of the gripper--refinement
    relationship on RoboTwin~2.0.}
    The plots show the 14-dimensional bimanual action trajectories for
    representative RoboTwin~2.0 tasks, including Cartesian position, rotation,
    and gripper commands for both arms. Red shaded regions denote intervals
    with high offline refinement demand, and red dashed boxes indicate
    pronounced left- or right-gripper transitions. Despite differences in task
    structure, arm coordination, and interaction frequency, high-refinement
    intervals consistently occur near gripper-state changes. The pattern
    observed for both arms indicates that the gripper-based refinement signal
    generalizes beyond the single-arm action representation used in LIBERO.}
    \label{fig:robotwin-gripper-refinement}
\end{figure*}

\begin{table*}[!t]
    \centering
    \scriptsize
    \renewcommand{\arraystretch}{1.04}
    \setlength{\tabcolsep}{2.5pt}
    \begin{tabular*}{\textwidth}{@{\extracolsep{\fill}}lrrrrrrrrr@{}}
        \toprule
        & \multicolumn{5}{c}{Pooled metrics} & \multicolumn{4}{c}{Task Pred AP} \\
        \cmidrule(lr){2-6}\cmidrule(l){7-10}
        Probe signal & Pred F1 & Pred AP & Pearson & Spearman & AUROC & L-10 & Goal & Object & Spatial \\
        \midrule
        v0 std & 0.709 & 0.693 & 0.498 & 0.340 & 0.847 & 0.851 & 0.212 & 0.958 & 0.827 \\
        v0 half MAD & 0.694 & 0.688 & 0.475 & 0.294 & 0.843 & 0.831 & 0.229 & 0.934 & 0.838 \\
        v0 half L2 & 0.689 & 0.679 & 0.486 & 0.308 & 0.835 & 0.824 & 0.215 & 0.945 & 0.844 \\
        x1 std & 0.462 & 0.427 & -0.007 & 0.010 & 0.534 & 0.469 & 0.399 & 0.598 & 0.390 \\
        x1 half MAD & 0.402 & 0.426 & -0.020 & -0.023 & 0.512 & 0.433 & 0.408 & 0.456 & 0.506 \\
        x1 half L2 & 0.352 & 0.389 & -0.044 & -0.106 & 0.457 & 0.372 & 0.402 & 0.435 & 0.502 \\
        \bottomrule
    \end{tabular*}
    \caption{
        \textbf{Comparison of first-step gripper signals for predicting future
        refinement demand on LIBERO.}
        All results are obtained from ImageWAM trajectories. Pred F1 and Pred AP denote prediction F1 and average precision for
        identifying task-local top-quartile high-refinement chunks. Precision
        and recall are omitted because the binary top-quartile selection makes
        them largely redundant with Pred F1. MAD denotes mean absolute delta,
        and task columns report Pred AP separately for each LIBERO task group.
        Pooled metrics are computed over 778 chunks after task-wise score
        standardization where required by the probe.
    }
    \label{tab:libero-probe-metrics}
\end{table*}

\begin{figure*}[!t]
    \centering
    \makebox[\textwidth][c]{\includegraphics[width=0.92\textwidth]{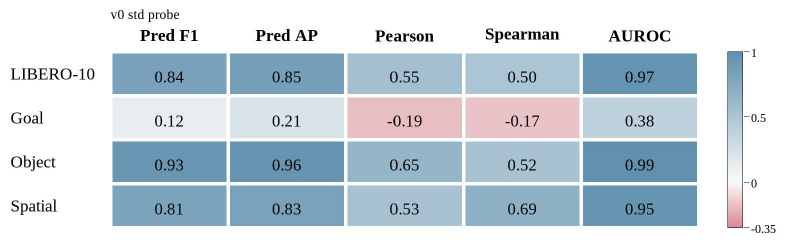}}
    \caption{\textbf{Task-wise behavior of the selected gripper-based probe on
    LIBERO.}
    The $4{\times}5$ heatmap reports the performance of the first-step
    gripper-velocity standard-deviation probe, $f_{\mathrm{std}}^{c}$, for each
    LIBERO task group. Columns report prediction F1, prediction average
    precision, Pearson correlation, Spearman correlation, and AUROC for
    identifying high-refinement chunks. The probe performs strongly on
    LIBERO-10, LIBERO-Object, and LIBERO-Spatial, while performance degrades on
    LIBERO-Goal where limited gripper activity provides insufficient variation
    for a gripper-specific refinement signal.}
    \label{fig:libero-probe-taskwise}
\end{figure*}

\begin{figure*}[!t]
    \centering
    \makebox[\textwidth][c]{\includegraphics[width=\textwidth]{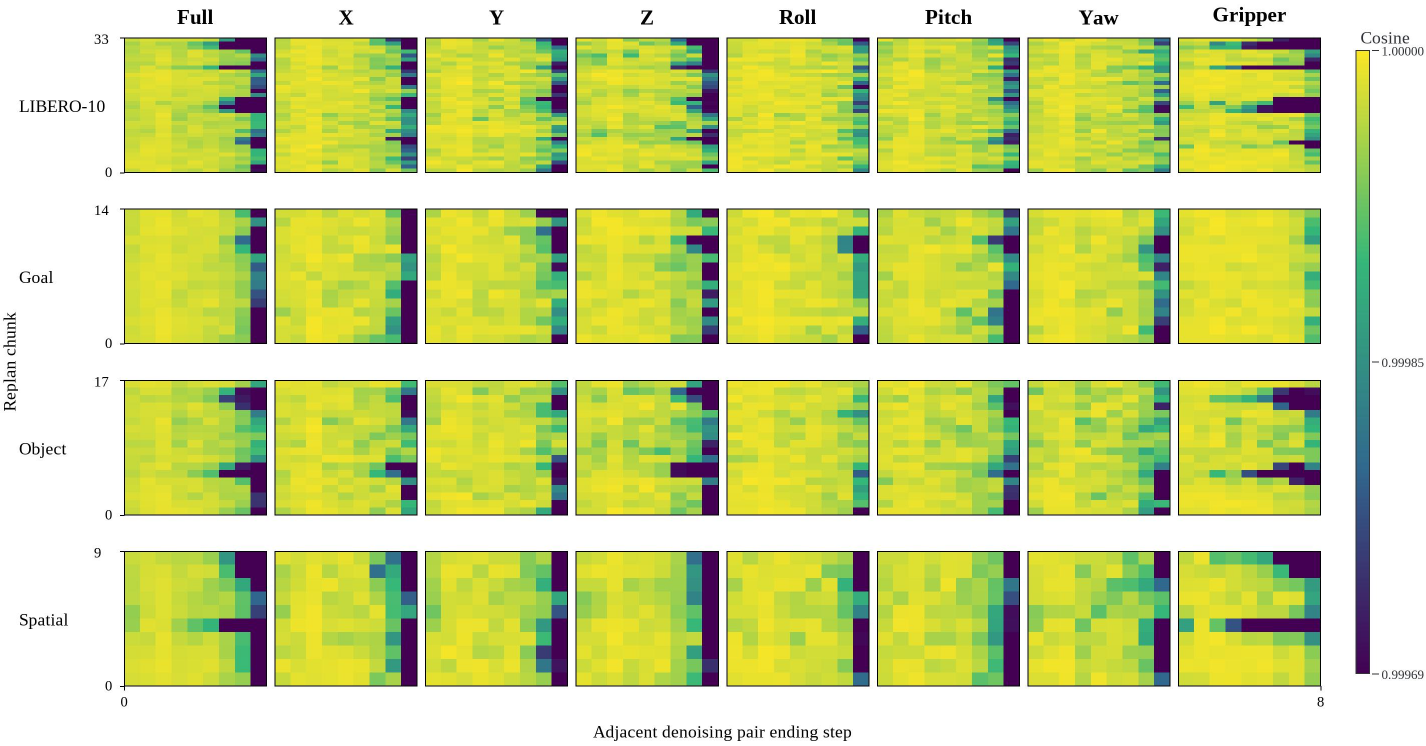}}
    \caption{\textbf{LIBERO action-dimension adjacent-denoising cosine overview.}
    Each heatmap reports the chunk-bucket average adjacent-step cosine similarity
    for either the full action vector or one individual action dimension. Rows
    correspond to LIBERO-10, Goal, Object, and Spatial task groups, and columns
    correspond to the full action, $x$, $y$, $z$, roll, pitch, yaw, and gripper
    dimensions. Lower cosine values indicate larger directional changes between
    adjacent denoising steps and therefore higher refinement demand. The figure
    shows that low-similarity regions concentrate mainly near late denoising
    steps and often become most pronounced during gripper-transition phases,
    while Goal tasks remain comparatively uniform and easy across action
    positions.}

    \label{fig:app-libero-action-dim-cosine-grid}
\end{figure*}

\subsubsection{Gripper-Based Refinement across Tasks and Embodiments}
\label{sec:gripper-refinement-analysis}

We further examine whether the relationship between gripper dynamics and
refinement demand is specific to a particular task or robot embodiment.
Figures~\ref{fig:libero-gripper-refinement} and
\ref{fig:robotwin-gripper-refinement} visualize the trajectories of individual
action dimensions over representative tasks from LIBERO and RoboTwin~2.0.
The shaded regions indicate intervals with high offline refinement demand,
measured from the variation of vector-field predictions along the remaining
integration trajectory. The red dashed boxes highlight intervals in which the
gripper command undergoes a pronounced transition.

On LIBERO, the correspondence appears consistently across tasks from the
Spatial, Object, and Long suites. Although the Cartesian and rotational action
components exhibit substantially different temporal patterns, regions of high
refinement demand frequently coincide with gripper opening or closing
transitions. This pattern is visible in both short interaction phases and
long-horizon tasks containing multiple manipulation stages, as shown in
Fig.~\ref{fig:libero-gripper-refinement}.

The same relationship extends to the 14-dimensional bimanual action space of
RoboTwin~2.0. As shown in Fig.~\ref{fig:robotwin-gripper-refinement}, difficult
integration intervals align with transitions of either the left or right
gripper across a range of bimanual tasks. The correspondence remains visible
despite substantial differences in arm trajectories, object interactions, and
the number and timing of gripper transitions. In tasks involving repeated
pick-and-place operations, multiple high-refinement intervals arise around
successive gripper-state changes, whereas tasks dominated by one arm exhibit a
more localized correspondence with the active gripper.

These results suggest that gripper dynamics provide a consistent indicator of
interaction-sensitive action phases rather than a task-specific heuristic.
Contact establishment, grasping, releasing, and object handover can introduce
rapid changes in the desired action trajectory and therefore require greater
late-stage vector-field refinement. The observed correspondence across
single-arm and bimanual policies supports using the first-step gripper-velocity
variation as a lightweight online signal for cycle-specific integration
allocation. This evidence establishes an empirical association rather than
implying that every gripper transition necessarily requires high refinement or
that all difficult intervals are caused exclusively by gripper motion.

\subsection{Probe-Signal Comparison}
\label{sec:probe-signal-comparison}

We compare several statistics derived from the first-step gripper signal for
predicting future refinement demand. Specifically, we evaluate the standard
deviation, mean absolute deviation, and $\ell_2$ variation computed from either
the first-step gripper vector field $v_0$ or the updated gripper state $x_1$.
A chunk is treated as difficult when its offline refinement demand falls within
the task-local top quartile. Table~\ref{tab:libero-probe-metrics} reports both
pooled prediction metrics and task-group-specific average precision. Precision
and recall are omitted because the binary probe prediction and the hard-label
target both use task-local top-quartile sets, making these columns redundant
with Pred F1 when the selected sets have the same size.

Statistics computed directly from $v_0$ consistently outperform their
$x_1$-based counterparts on the pooled evaluation. In particular, the
standard deviation of the first-step gripper-velocity profile achieves the
highest pooled F1 score of $0.709$, average precision of $0.693$, Pearson
correlation of $0.498$, and AUROC of $0.847$. The MAD- and $\ell_2$-based
$v_0$ variants perform similarly, indicating that the predictive relationship
is not specific to a single dispersion measure. In contrast, all statistics
derived from $x_1$ show substantially weaker classification performance and
near-zero Pearson correlation, suggesting that the vector-field prediction
retains more information about subsequent refinement demand than the
first updated latent state.

The task-wise results further show strong performance on LIBERO-10,
LIBERO-Object, and LIBERO-Spatial, although prediction remains considerably
more difficult on LIBERO-Goal. We therefore use
the first-step gripper-velocity variation in Eq.~\eqref{eq:gripper_std}
as the default online probe because it provides the strongest overall performance while
requiring only the first vector-field evaluation already performed by the
base solver.

\subsubsection{Task-Wise Probe Behavior}
Figure~\ref{fig:libero-probe-taskwise} reports the task-wise performance of
the selected first-step gripper-velocity standard-deviation probe. The probe
shows consistently strong predictive performance on LIBERO-10,
LIBERO-Object, and LIBERO-Spatial. Across these task groups, it achieves
high Pred F1 and Pred AP, together with positive Pearson and Spearman
correlations and AUROC values above $0.95$. These results indicate
that first-step gripper variation provides a stable signal of subsequent
refinement demand across tasks with different spatial layouts, objects, and
manipulation patterns.

The main exception is LIBERO-Goal, where the probe exhibits substantially
weaker classification and correlation performance. We attribute this
degradation to the limited gripper activity in the evaluated Goal task, which
reduces the dynamic range of the gripper-based signal. As also shown in
Fig.~\ref{fig:app-libero-action-dim-cosine-grid}, its refinement demand remains
relatively low and uniform across action positions compared with the other task
groups, leaving few distinctive high-refinement intervals for the probe to
identify. Consequently, the gripper-based statistic provides limited
discriminative information when action generation is dominated by smooth arm
motion rather than grasping or releasing.

\subsubsection{Action-Dimension-Wise Refinement Patterns}
Figure~\ref{fig:app-libero-action-dim-cosine-grid} further decomposes
integration-time regularity by visualizing adjacent-denoising cosine
similarity separately for the full action vector and for each individual
action dimension across different LIBERO task groups. Each row corresponds to
a task group, and each column isolates one action dimension, allowing the
refinement behavior to be examined jointly over replanning chunks and action
positions. Overall, most panels remain highly similar during the early
denoising stage, while lower cosine values concentrate near the final
refinement steps, consistent with the global near-linear-to-nonlinear
trajectory pattern described in the integration-time analysis above.

This decoupled view further reveals that difficult refinement intervals are
not distributed uniformly across action dimensions. In particular, localized
drops in adjacent-step cosine frequently appear in the gripper column, and
these drops align with action-time regions where the gripper command changes.
The same intervals often coincide with increased variation in the full-action
panel, indicating that gripper-state transitions are a major source of local
refinement demand. By contrast, dimensions such as translation and rotation
often remain more regular except near interaction-sensitive phases. The Goal
tasks also appear comparatively uniform and easy across action positions,
showing fewer pronounced low-similarity regions than the other task groups.
Taken together, these results provide a more fine-grained view of the same
phenomenon: denoising difficulty rises around gripper-transition phases, and
this pattern remains visible after disentangling the action vector into its
individual dimensions.

\subsection{Generalization to Dexterous Manipulation}
\label{sec:dexterous_manipulation}

\begingroup{}
To test whether first-step action dynamics remain informative beyond
conventional grippers, we evaluate AVATAR on DexJoCo using 16- or
32-dimensional hand-joint representations. The refinement signal is derived
from first-step hand-joint velocity profiles. The resulting probe achieves
Spearman correlation 0.761 with offline refinement demand and AUROC 0.922
for identifying high-refinement chunks. Table~\ref{tab:dexterous_manipulation}
reports 5.10$\times$ speedup and 53.7\% task success, compared with 54.1\%
for dense inference. These results suggest that action coordinates associated
with dexterous motion can also support cycle-specific computation allocation.
\endgroup{}

\begin{table}[t]
    \centering
    \begingroup{}
    \small
    \setlength{\tabcolsep}{6pt}
    \begin{tabular}{lcc}
        \toprule
        Metric & Dense & AVATAR \\
        \midrule
        Task success (\%) & 54.1 & 53.7 \\
        Speedup & 1.00$\times$ & 5.10$\times$ \\
        \midrule
        Spearman correlation & -- & 0.761 \\
        AUROC & -- & 0.922 \\
        \bottomrule
    \end{tabular}
    \caption{\textbf{Dexterous manipulation on DexJoCo.}
    The probe uses first-step hand-joint velocity profiles rather than
    conventional gripper coordinates. Spearman correlation and AUROC
    measure probe prediction performance; ``--'' denotes unreported values.}
    \label{tab:dexterous_manipulation}
    \endgroup{}
\end{table}

\subsection{Comparison with Reduced-Step Dense Sampling}
\label{sec:uniform_sampling}

\begingroup{}
Reduced-step dense sampling directly shortens the integration schedule and
evaluates every action position at each remaining step. Fixed and adaptive
integration instead retain the native $K=10$ schedule and reuse vector fields
between selected evaluations. Table~\ref{tab:uniform_sampling} summarizes
reduced-step sampling results alongside native-schedule integration-only
references, with action-time reuse disabled for the fixed and adaptive rows.

The reported $K=3$ and $K=4$ results trade success for acceleration. Raising
the uniform step count to five yields 79.1\% success at 1.89$\times$ speedup,
whereas the adaptive reference reports 79.2\% at 2.44$\times$. The native
dense, fixed, and adaptive references reproduce the $\pi_{0.5}$/RoboTwin 2.0
integration-only ablation in Table~\ref{tab:ablation}. Uniform sampling and
native-schedule reuse are reported as separate measurement groups.
\endgroup{}

\begin{table}[t]
    \centering
    \begingroup{}
    \small
    \setlength{\tabcolsep}{5pt}
    \begin{tabular}{lrr}
        \toprule
        Configuration & Success (\%) & Speedup \\
        \midrule
        Dense ($K=10$) & 79.7 & 1.00$\times$ \\
        Fixed integration & 71.6 & 2.32$\times$ \\
        \midrule
        Uniform dense ($K=3$) & 68.4 & 3.17$\times$ \\
        Uniform dense ($K=4$) & 72.6 & 2.32$\times$ \\
        Uniform dense ($K=5$) & 79.1 & 1.89$\times$ \\
        \midrule
        Adaptive integration & 79.2 & 2.44$\times$ \\
        \bottomrule
    \end{tabular}
    \caption{\textbf{Reduced-step dense sampling and native-schedule reuse.}
    Dense, fixed, and adaptive entries reproduce the $\pi_{0.5}$/RoboTwin 2.0
    integration-only reference. Uniform-step results form a separate
    measurement group. Speedups are normalized to each group's dense baseline.}
    \label{tab:uniform_sampling}
    \endgroup{}
\end{table}

\end{document}